\documentclass[10pt,twocolumn,letterpaper]{article}

\usepackage[pagenumbers]{cvpr}
\usepackage[pagebackref,breaklinks,colorlinks,allcolors=cvprblue]{hyperref}
\usepackage[table]{xcolor}
\usepackage{cuted}
\usepackage{caption}
\usepackage[colorinlistoftodos,textsize=small]{todonotes}
\definecolor{lightblue}{RGB}{225,232,240}
\definecolor{cvprblue}{rgb}{0.21,0.49,0.74}
\newcommand{\our}[1]{\cellcolor{lightblue}#1}

\def\confName{CVPR}
\def\confYear{2027}

\title{StructArt: Dense-to-Structural Representation and Learning for \\Physical Articulation Inference}

\author{
Haiyan Sun$^{1*}$ \quad Dan Wang$^{2*}$ \quad Xinrui Cui$^{1}$ \\
$^{1}$University of North Texas \quad $^{2}$University of Arizona \\
}

\begin{document}
\maketitle

\begin{strip}
\centering
    \includegraphics[width=0.95\textwidth]{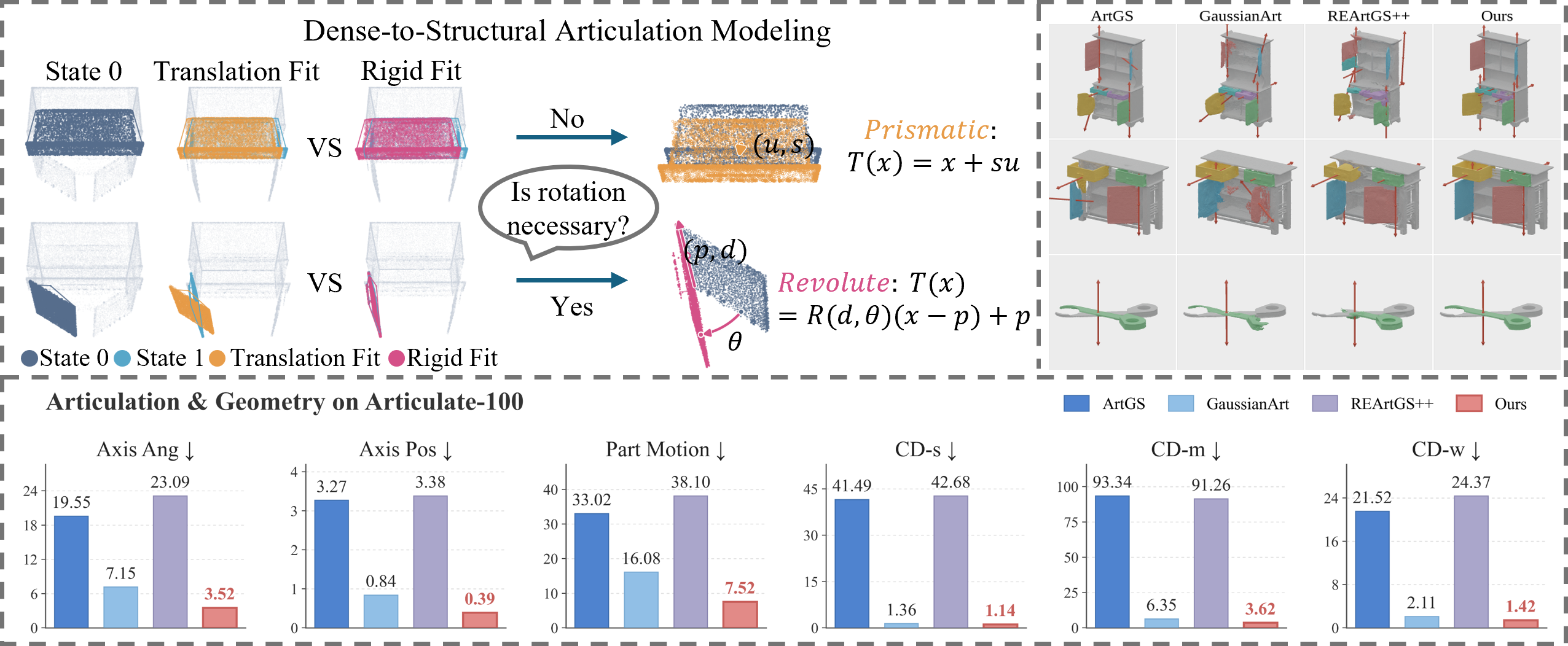}
    \vspace{-5pt}
    \captionof{figure}{\textbf{StructArt infers explicit articulation from reconstructed Gaussian geometry.} From part-aware Gaussian reconstructions of two observed states, translation-only and rigid hypotheses compete to determine whether rotational freedom is necessary; the selected motion is then instantiated as an explicit prismatic or revolute joint. Qualitative comparisons (top right) and quantitative results on Articulate-100 (bottom) demonstrate substantially improved joint-axis and geometric accuracy over Gaussian-based baselines.}
    \label{fig:teaser}
\end{strip}

{
\renewcommand{\thefootnote}{\fnsymbol{footnote}}
\footnotetext[1]{Equal contribution.}
}

\begin{abstract}
Articulated object reconstruction recovers part geometry and the kinematic structure governing motion from multi-view observations. Although 3D Gaussian Splatting reconstructs high fidelity geometry, its independently optimized, nonuniform primitives lack stable cross-state identities, whereas an entire rigid part follows a single motion governed by only a few parameters. We present StructArt, a dense-to-structural framework for physical articulation inference from two-state multi-view RGB-D observations. StructArt decouples dense Gaussian reconstruction from compact structural motion reasoning: principal-structure matching establishes cross-state pseudo-correspondences, while competing rigid and translation-only hypotheses determine whether rotational freedom is physically necessary. Type-specific cues then initialize explicit joint models: a line-like low-motion support near the part-base boundary initializes the revolute axis point and direction, whereas consensus cross-state displacement initializes the prismatic translation direction and magnitude. These parameters are further refined through bidirectional Gaussian and rendering consistency with geometry fixed. Across four benchmarks, StructArt substantially improves movable-part geometry and articulation estimation in large-scale and multi-part settings, and achieves 98.95\% joint-type prediction accuracy on Articulate-100.
\end{abstract}
    
\vspace{-10pt}
\section{Introduction}
Articulated objects are ubiquitous in human environments and are central to robotic manipulation~\cite{wu2021vat,ma2023sim2real,geng2023gapartnet,mo2021where2act,xu2022universal}, simulation~\cite{xiang2020sapien,tao2024maniskill3}, and digital-twin applications~\cite{jiang2022ditto,weng2024neural}. Reconstructing an articulated object requires recovering not only its part-level geometry but also the kinematic structure that governs how its parts move. Given multi-view observations of an object in different states, the task is therefore to infer a decomposition into rigid parts and estimate, for each movable part, its joint type and kinematic parameters. 3D Gaussian Splatting (3DGS)~\cite{kerbl20233d} is an attractive foundation because its explicit primitives and efficient differentiable rasterization enable high-quality multi-view reconstruction. However, articulated reconstruction must additionally associate parts across states and recover physically valid joint models.

Recent Gaussian-based methods jointly optimize object geometry, Gaussian-level part assignments, and kinematic variables through differentiable rendering~\cite{liu2025building,shen2026gaussianart,yu2026part,kim2025screwsplat,wu2026reartgs++}. When motion is encoded as a free rigid transformation, its physical decomposition requires a joint-type prior. ArtGS~\cite{liu2025building} estimates this prior through a warm-up strategy and rotation-magnitude thresholding, yet prediction errors remain. Coupling part assignments with kinematics allows geometry, segmentation, and motion errors to compensate, making optimization prone to poor local optima~\cite{lin2025splart}. The root cause is a mismatch between dense Gaussian geometry and low-dimensional articulated motion. Independently reconstructed states contain unordered, nonuniform Gaussian primitives that vary in count, density, and visibility; their identities, assignments, and motion estimates are therefore sensitive to densification, partial observations, and segmentation noise. In contrast, all samples of a rigid part share a motion governed by a few variables. Treating dense primitives as independent articulation evidence thus introduces redundant freedom and can turn reconstruction noise into spurious rotation, translation, or axis drift.

Our key observation is that discriminative motion information concentrates in a few characteristic geometric structures. A rigid part's intrinsic principal structure remains stable across pose changes, enabling compact structural keypoints to be matched without Gaussian identity. Their displacements are likewise constrained: prismatic articulation produces a nearly uniform field along one direction, whereas revolute articulation produces spatially varying displacements and a line-like low-motion structure near the part-base boundary. So the key challenge is to recover the compact structure shared by all Gaussians of the same rigid part, on which motion can be estimated reliably.

Based on this observation, we propose StructArt, which abstracts dense Gaussian geometry into a compact structural representation for articulation reasoning. As illustrated in Fig.~\ref{fig:pipeline}, we independently reconstruct and freeze part-aware Gaussians at both states, then abstract each part into a principal-frame structural representation for cross-state matching. Competing unconstrained rigid and translation-only hypotheses determine whether rotational freedom is required, thereby identifying the joint type. Conditioned on this type, StructArt constructs an explicit joint model with type-specific initialization: a line-like low-motion support near the part-base boundary initializes the revolute axis point and direction, after which geometric alignment estimates the rotation angle, whereas a consensus displacement initializes the prismatic direction and magnitude. Finally, with the dense geometry fixed, we refine only the joint parameters through bidirectional cross-state Gaussian geometry and feature consistency together with multi-view RGB-D rendering consistency. This separation prevents reconstruction variables from compensating for kinematic errors.

Our contributions are as follows:
\begin{itemize}
    \item We introduce a dense-to-structural formulation that retains part-aware Gaussians for detailed reconstruction while transferring articulation reasoning to compact structures, thereby limiting redundant degrees of freedom and geometry-motion compensation.
    \item We construct cross-state pseudo-correspondences through principal-structure canonicalization and introduce competing unconstrained rigid and translation-only hypotheses to determine whether rotational freedom is necessary, enabling robust joint-type prediction.
    \item We construct explicit, type-specific joint models initialized from characteristic motion patterns. With geometry fixed, we optimize only the joint parameters through bidirectional Gaussian and rendering consistency.
    \item Extensive experiments across four benchmarks show consistent gains in geometry reconstruction and kinematic estimation, while controlled ablations validate the effectiveness of each component.
\end{itemize}

\section{Related Work}
\subsection{Articulated Object Geometry Reconstruction}
Implicit neural approaches represent 3D geometry as continuous SDF, occupancy, or radiance fields~\cite{noguchi2021neural,swaminathan2024leia,tseng2022cla,wang2021neus,weng2024neural}. Learned methods such as A-SDF~\cite{mu2021sdf}, Ditto~\cite{jiang2022ditto}, CARTO~\cite{heppert2023carto}, and CLA-NeRF~\cite{tseng2022cla} encode object shape and articulation through data-driven priors. Instance-specific methods instead optimize neural fields directly from observations: PARIS~\cite{liu2023paris} and Articulate-Your-NeRF~\cite{deng2024articulate} couple implicit geometry reconstruction with articulation estimation, while DTA~\cite{weng2024neural} first reconstructs the observed states independently and subsequently associates them through cross-state correspondences.

The explicit representation and efficient rendering of 3D Gaussian Splatting~\cite{kerbl20233d} have motivated recent advances in 4D reconstruction~\cite{katsumata2024compact,wu20244d,lei2024gart}. Building on these advances, ArtGS~\cite{liu2025building} and ArticulatedGS~\cite{guo2025articulatedgs} recover canonical Gaussian geometry with part-level dynamics, whereas GaussianArt~\cite{shen2026gaussianart} jointly learns soft part affiliations and motion bases. Part$^{2}$GS~\cite{yu2026part} introduces part-aware embeddings and physical constraints, REArtGS++~\cite{wu2026reartgs++} employs planar Gaussians with geometric regularization, and ArtMesh~\cite{yuan2026artmesh} replaces unstructured primitives with connected part-aware meshes. These methods largely reason about articulation within the dense reconstruction representation. In contrast, StructArt preserves state-wise geometry with dense Gaussians but transfers motion inference to a compact structural representation.

\subsection{Articulation Modeling and Estimation}
A prevalent line of instance-specific methods represents articulation implicitly in transformation space, optimizing a rigid transformation or an equivalent dual-quaternion representation to describe motion across observed states~\cite{weng2024neural,liu2025building,shen2026gaussianart,yu2026part}. In these formulations, physical joint attributes are not optimized as independent variables, but are instead inferred or decomposed from the recovered motion when required. PARIS~\cite{liu2023paris} jointly learns neural fields and articulation, whereas ArtGS~\cite{liu2025building}, GaussianArt~\cite{shen2026gaussianart}, ArticulatedGS~\cite{guo2025articulatedgs}, Part$^{2}$GS~\cite{yu2026part}, REArtGS++~\cite{wu2026reartgs++}, and ScrewSplat~\cite{kim2025screwsplat} jointly or progressively optimize Gaussian geometry, part decomposition, and motion variables. Such coupling can admit compensating solutions in which errors in geometry or segmentation are absorbed by inaccurate motion estimates, and vice versa. ArtMesh alleviates this ambiguity by fixing the reconstructed meshes during bidirectional motion refinement~\cite{yuan2026artmesh}. We instead model articulation directly in physical joint space, using explicit revolute or prismatic parameters initialized from compact structural features. We then refine only these kinematic variables with bidirectional Gaussian-level and rendering consistency. By separating reconstruction from articulation estimation, our formulation limits geometry-motion compensation and supports more accurate recovery of both object geometry and kinematics.

\section{Method}
\label{sec:method}

\subsection{Framework Overview}
\label{sec:method_overview}
Given multi-view RGB-D observations of an articulated object in two states, our goal is to recover its part-level geometry together with an explicit kinematic model. For each movable part, we infer the type of its associated joint as either revolute or prismatic and estimate the corresponding kinematic parameters: the axis direction, axis point, and rotation angle for a revolute joint, or the translation direction and displacement for a prismatic joint.

\begin{figure*}[t]
  \centering
  \includegraphics[width=0.95\textwidth]{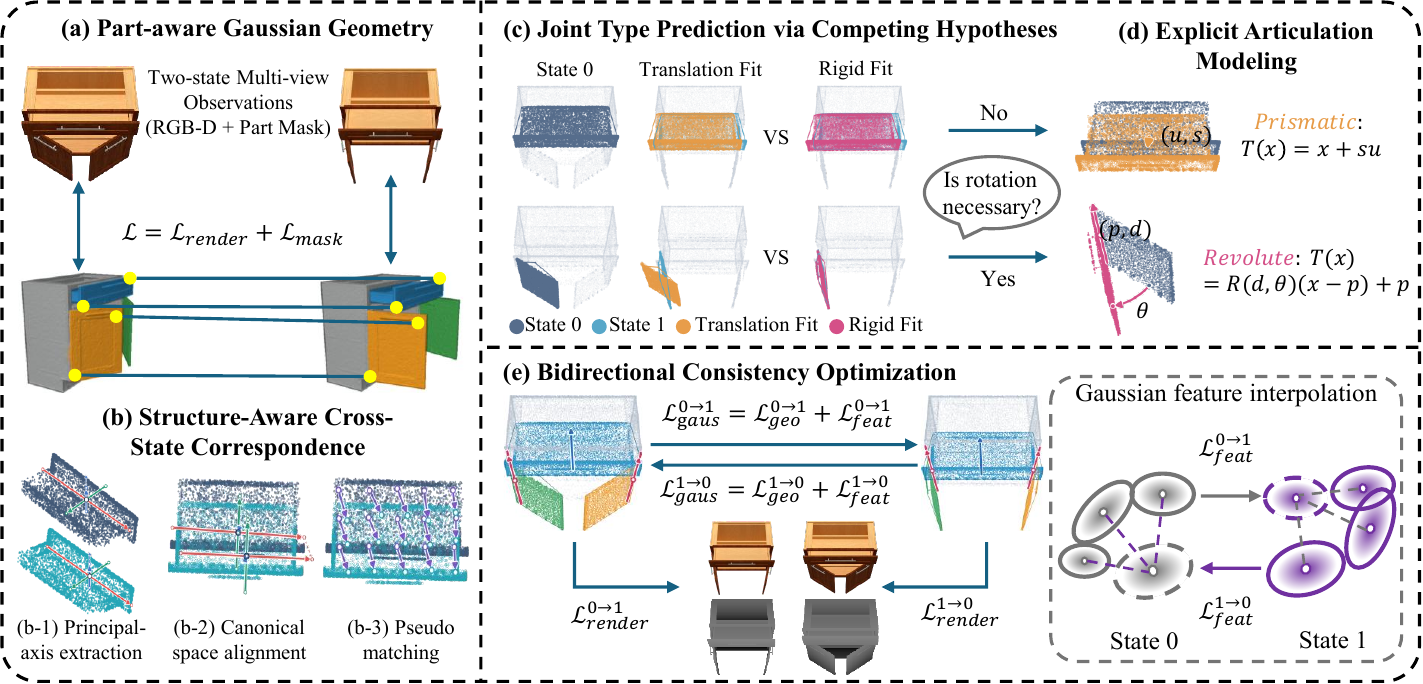}
  \caption{\textbf{Overview of StructArt.}
  Given multi-view RGB-D observations and part masks at two states,
  (a) StructArt independently reconstructs dense part-aware Gaussian
  geometry and freezes it as reliable state-wise observations.
  From these fixed representations, (b) principal-frame matching establishes cross-state pseudo-correspondences.
  These correspondences provide the motion evidence used in
  (c) to compare translation-only and unconstrained rigid hypotheses,
  thereby determining whether rotational freedom is required.
  The selected joint type and its characteristic structural evidence
  are then converted in (d) into an initialized explicit prismatic
  $(\mathbf u,s)$ or revolute
  $(\mathbf p,\mathbf d,\theta)$ model.
  Starting from this structure-guided initialization,
  (e) optimizes only the physical joint parameters through bidirectional
  Gaussian geometry and feature consistency together with multi-view
  RGB-D rendering consistency.}
  \label{fig:pipeline}
\end{figure*}

Unlike existing Gaussian-based approaches, where articulation estimation is performed directly on or jointly optimized with dense Gaussian primitives~\cite{liu2025building,shen2026gaussianart,wu2026reartgs++}, a strategy that can be susceptible to poor local optima when reconstruction and articulation are jointly optimized~\cite{lin2025splart}, StructArt adopts distinct representations for geometry reconstruction and articulation. As shown in Fig.~\ref{fig:pipeline}, dense part-aware Gaussians preserve the detailed appearance and geometry of each state, while a principal-frame structural representation captures the intrinsic part organization and provides compact structural evidence for cross-state motion estimation. Based on this structural representation, we first obtain a coarse articulation estimate for each movable part, including its associated joint type and kinematic parameters. These estimates are then used to initialize an explicit joint model, which is further refined through a bidirectional consistency objective.

\subsection{Part-Aware Gaussian Geometry}
\label{sec:part_gaussian_reconstruction}

We independently reconstruct each observed state as a dense 3D Gaussian model using multi-view RGB-D observations. The Gaussian geometry and appearance are optimized by
\begin{equation}
    \label{eq:render_loss}
    \mathcal L_{\mathrm{render}}
    =\lambda_{\mathrm{\mathcal L_1}}\mathcal L_I
    +\lambda_{\mathrm{SSIM}}\mathcal L_{\mathrm{D\text{-}SSIM}}
    +\lambda_D\|\widehat D-D\|_1,
\end{equation}
where $\mathcal L_I=\|\widehat{\mathbf I}-\mathbf I\|_1$ and $\mathcal L_{\mathrm{D\text{-}SSIM}}=1-\mathrm{SSIM}(\widehat{\mathbf I},\mathbf I)$ measure photometric and structural image agreement~\cite{kerbl20233d}, while the final term constrains rendered depth. Here, $(\widehat{\mathbf I},\widehat D)$ and $(\mathbf I,D)$ denote the rendered and observed RGB-D pairs, respectively. This supervision establishes the dense state-wise geometry used for subsequent part-aware modeling.

Following GaussianArt~\cite{shen2026gaussianart}, we fine-tune SAM2~\cite{ravi2025sam} for articulated part segmentation to generate multi-view part masks $\mathbf M$. We associate each Gaussian with a part-assignment vector $\mathbf w_i\in[0,1]^K$, where $w_{i,k}$ denotes its probability of belonging to part $k$ and $\sum_k w_{i,k}=1$. Rasterizing these weights produces a per-pixel part distribution $\widehat{\mathbf M}$, which is supervised by the generated part masks through cross-entropy:
\begin{equation}
    \mathcal L_{\mathrm{mask}}
    =-\frac{1}{|\Omega|}
    \sum_{\mathbf q\in\Omega}\sum_{k=1}^{K}
    M_k(\mathbf q)\log \widehat M_k(\mathbf q),
\end{equation}
where $\Omega$ denotes the set of valid image pixels $\mathbf q$. Rendering and mask supervision are combined as $\mathcal L=\mathcal L_{\mathrm{render}}+\mathcal L_{\mathrm{mask}}$ to jointly refine the Gaussian representation and its part assignments. The resulting state-wise part-aware Gaussian models are then frozen for subsequent cross-state structural analysis.

\subsection{Dense-to-Structural Representation for Articulation Inference}
Given the reconstructed dense part-aware Gaussian representations of the two observed states (\hyperref[sec:part_gaussian_reconstruction]{Sec.~\ref*{sec:part_gaussian_reconstruction}}), we infer the cross-state articulation from compact part-level structural representations rather than directly reasoning over individual Gaussian primitives. Since direct cross-state matching is unreliable under large articulation and unconstrained rigid fitting may introduce spurious rotation, we match the principal-frame structural representations of each part across states to establish pseudo-correspondences in a shared canonical space (\hyperref[sec:structural_matching]{Sec.~\ref*{sec:structural_matching}}). We then use two competing hypotheses to infer the joint type for subsequent explicit kinematic modeling (\hyperref[sec:joint type infer]{Sec.~\ref*{sec:joint type infer}}).

\subsubsection{Structure-Aware Cross-State Correspondence}
\label{sec:structural_matching}
Directly matching individual Gaussians across the two independently reconstructed states is unreliable. Even for the same rigid part, the two states may contain different numbers of Gaussians with different locations and sampling densities, so an individual Gaussian in one state does not necessarily have a well-defined counterpart in the other. To resolve this mismatch, we characterize each part by the principal structure of its part-level Gaussian geometry. As illustrated in Fig.~\ref{fig:pipeline}(b), the resulting low-dimensional representation summarizes thousands of dense primitives through three principal axes and their spatial extents, providing a shared canonical space in which reliable cross-state correspondences can be established.

We apply the following construction independently to the two observed states. Let $\mathcal P_k=\{\boldsymbol\mu_{k,i}\}_{i=1}^{N_k}$ denote the Gaussian centers of part $k$, with centroid $\mathbf o_k=\frac{1}{N_k}\sum_i\boldsymbol\mu_{k,i}$, and define $\widetilde{\boldsymbol\mu}_{k,i}=\boldsymbol\mu_{k,i}-\mathbf o_k$. We obtain its principal frame from
\begin{equation}
    \mathbf C_k=\frac{1}{N_k-1}\sum_i
    \widetilde{\boldsymbol\mu}_{k,i}\widetilde{\boldsymbol\mu}_{k,i}^{\mathsf T}
    =\mathbf U_k\mathbf\Lambda_k\mathbf U_k^{\mathsf T},
\end{equation}
where the columns of $\mathbf U_k$ define the three principal axes and $\mathbf\Lambda_k$ contains their corresponding geometric variances. We compute the principal frames independently for the two states. Since each eigenvector is determined only up to sign, and the axis ordering becomes unreliable when two variances are close, we resolve these ambiguities by exhaustively evaluating all 48 signed permutations of the target axes. Each Gaussian center is then expressed in the aligned principal frame and normalized by the spatial extent along each axis, yielding a shared canonical representation that preserves the part-internal spatial organization across states. Nearest-neighbor matching is performed in this canonical space, and the resulting matches are mapped back to the original 3D Gaussian centers to form the pseudo-correspondence set $\mathcal C_k$.

\subsubsection{Joint Type Prediction via Competing Hypotheses}
\label{sec:joint type infer}
Given the pseudo-correspondence set $\mathcal C_k=\{(\mathbf x_{k,i}^0,\mathbf x_{k,i}^1)\}_{i=1}^{N_k^{\mathrm c}}$ containing $N_k^{\mathrm c}$ matched pairs, we can estimate the cross-state motion of part $k$ using an unconstrained rigid alignment. However, since the two Gaussian representations are reconstructed independently, the inferred pseudo-correspondences are inevitably affected by reconstruction and matching errors. An unconstrained rigid fit may therefore absorb such errors through spurious rotational components~\cite{agostinho2021just,zhao2025progressive}, making the estimated rotation itself unreliable evidence for a revolute joint. We thus cast joint-type inference as a test of whether the observed state change actually requires a rotational degree of freedom: if a translation-only model already provides a sufficient explanation of the motion, introducing rotation is unnecessary. As illustrated in Fig.~\ref{fig:pipeline}(c), we therefore fit two competing motion hypotheses: an unconstrained rigid hypothesis $(\widehat{\mathbf R}_k,\widehat{\mathbf t}_k)$ and a translation-only hypothesis $\widetilde{\mathbf t}_k$ with $\mathbf R=\mathbf I_3$, where $\mathbf I_3$ is the $3\times3$ identity matrix.

Each hypothesis induces a candidate transformation of part $k$. We evaluate how well it explains the observed state change by the residual geometric discrepancy
\begin{equation}
\begin{aligned}
    T_k^h(\mathbf x)
    &=
    \begin{cases}
        \widehat{\mathbf R}_k\mathbf x+\widehat{\mathbf t}_k,
        & h=\mathrm{Rigid},\\
        \mathbf x+\widetilde{\mathbf t}_k,
        & h=\mathrm{Trans},
    \end{cases}\\
    \mathrm{CD}_k^h
    &=\mathrm{CD}_{\rho}\!\left(T_k^h(\mathcal P_k^0),
      \mathcal P_k^1\right),\\
    G_k
    &=\mathrm{CD}_k^{\mathrm{Trans}}
      -\mathrm{CD}_k^{\mathrm{Rigid}},
\end{aligned}
\end{equation}
where $T_k^h$ applies hypothesis $h\in\{\mathrm{Rigid},\mathrm{Trans}\}$ to all source-state Gaussian centers, $\mathrm{CD}_k^h$ is the resulting robust trimmed Chamfer distance to the target geometry, and $\rho$ is the retention ratio. The gap $G_k$ measures the reduction in geometric error obtained by allowing rotation. We classify the part as revolute only if the rigid model reduces this residual beyond a fixed relative margin; otherwise, it is classified as prismatic. The inferred type $\widehat{\tau}_k$ determines the explicit parameterization and initialization used in the next stage.

\subsection{Explicit Articulation Modeling}
\label{sec:joint_initialization}
The decomposed part motion identifies the joint type, but fitting its continuous physical parameters remains a coupled, non-convex problem~\cite{guo2026articulat3d}. In particular, the axis location, direction, and angle of a revolute joint are strongly coupled: an inaccurate axis can be partially compensated by the rotation angle and its induced translation, producing plausible endpoint alignment but an incorrect articulation model. Such compensation makes random initialization susceptible to poor local optima during subsequent optimization. We therefore re-parameterize the motion explicitly within the selected physical joint type, and subsequently initialize its continuous parameters from the recovered cross-state structure:
\begin{equation}
    T_k(\mathbf x)=
    \begin{cases}
        \mathbf R(\mathbf d_k,\theta_k)(\mathbf x-\mathbf p_k)+\mathbf p_k,
        & \widehat\tau_k=\mathrm{Rev},\\
        \mathbf x+s_k\mathbf u_k,
        & \widehat\tau_k=\mathrm{Pri},
    \end{cases}
\end{equation}
where $(\mathbf p_k,\mathbf d_k,\theta_k)$ denote a point on the revolute axis, its unit direction, and the rotation angle, respectively, while $(\mathbf u_k,s_k)$ denote the prismatic direction and displacement. 
Writing either joint transform in rigid form $T_k(\mathbf x)=\mathbf R_k\mathbf x+\mathbf t_k$, a revolute joint has $\mathbf R_k=\mathbf R(\mathbf d_k,\theta_k)$ and satisfies the zero-pitch constraint

\begin{equation}
    \mathbf t_k
    =
    \bigl(\mathbf I_3-\mathbf R(\mathbf d_k,\theta_k)\bigr)\mathbf p_k.
\end{equation}
For a prismatic joint, $\mathbf R_k=\mathbf I_3$ and the translation is constrained to
\begin{equation}
    \mathbf t_k
    =
    s_k\mathbf u_k.
\end{equation}
The static base uses the identity transformation, and the selected physical model removes degrees of freedom that are inconsistent with the recovered articulation.

\begin{figure}[t]
  \centering
  \includegraphics[width=\columnwidth]{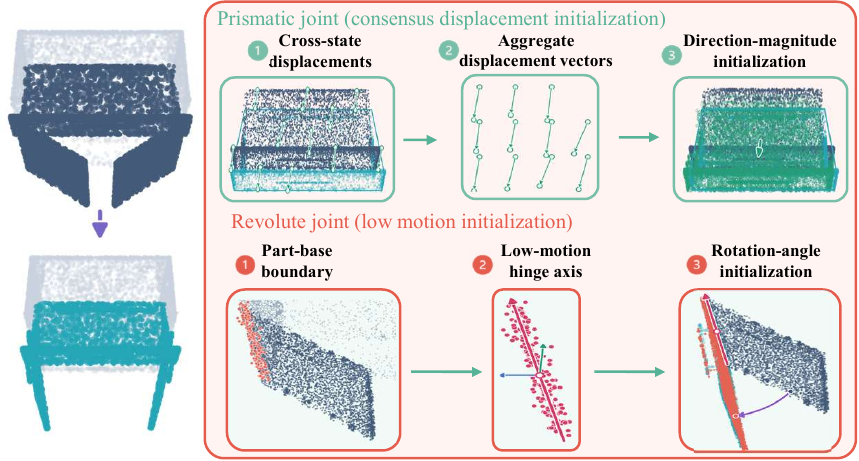}
  \caption{\textbf{Structure-guided initialization of explicit joint
  parameters.}
  For a prismatic joint (top), the cross-state pseudo-correspondences provide a consensus displacement whose direction and magnitude initialize $(\mathbf u_k,s_k)$. For a revolute joint (bottom), the low-motion structure near the part-base boundary initializes the axis point and direction $(\mathbf p_k,\mathbf d_k)$, after which geometric alignment determines the initial rotation angle $\theta_k$.}
  \label{fig:joint_initialization}
  \vspace{-5pt}
\end{figure}

Although the unconstrained rigid hypothesis provides an effective coarse estimate of the part-level rotation and translation, geometric symmetry can make cross-state structural alignment ambiguous and lead to unstable kinematic decomposition. To mitigate this ambiguity and improve robustness, we initialize the explicit joint parameters using joint-type-specific structural cues from the cross-state geometry, as illustrated in Fig.~\ref{fig:joint_initialization}.

\paragraph{Revolute joint initialization.}
For a revolute joint, the hinge lies near the interface between the movable part and the static base and remains nearly stationary across states. We identify this part-base boundary directly from the source-state part-aware Gaussian geometry and compare it with the base-aligned target part to extract a low-motion support $\mathcal H_k$. Since this support is approximately line-like along the hinge, we initialize the revolute axis by
\begin{equation}
    \mathbf p_k^{(0)}
    =\operatorname{center}(\mathcal H_k),
    \quad
    \mathbf d_k^{(0)}
    =\operatorname{eig}_{\max}
    \!\left(\operatorname{Cov}(\mathcal H_k)\right).
\end{equation}
The center and dominant covariance direction of $\mathcal H_k$ determine a point on the axis and its orientation, respectively. With this axis fixed, we initialize the rotation angle from the state-wise part geometry:
\begin{equation}
    \theta_k^{(0)}
    =\arg\min_{\theta\in[-\pi,\pi]}
    \mathrm{CD}\!\left(
        \mathcal R_{k,\theta}(\mathcal P_k^0),
        \widetilde{\mathcal P}_k^1
    \right),
\end{equation}
where $\mathcal R_{k,\theta}$ rotates the source part by $\theta$ about the initialized axis $(\mathbf p_k^{(0)},\mathbf d_k^{(0)})$, and $\widetilde{\mathcal P}_k^1$ denotes the target-part geometry after base alignment. We first search the full angular range and then refine the best candidate locally. The selected angle minimizes the symmetric Chamfer distance between the rotated source part and the target part, yielding $(\mathbf p_k^{(0)},\mathbf d_k^{(0)},\theta_k^{(0)})$ without requiring pointwise cross-state correspondence.

\vspace{-5pt}
\paragraph{Prismatic joint initialization.}
For a prismatic joint, the cross-state displacements induced over a rigid part concentrate around a common translation. We estimate this part-level consensus displacement from $\mathcal C_k$ and use its direction and magnitude to initialize $\mathbf u_k^{(0)}$ and $s_k^{(0)}$, respectively. This collective estimate suppresses correspondence noise and provides a robust initialization of the shared translation direction and magnitude.

\subsection{Bidirectional Consistency Optimization}
\label{sec:dual_consistency}
To avoid the poor local optima caused by jointly performing reconstruction and articulation estimation~\cite{lin2025splart}, we keep the reconstructed geometry, appearance, and part decomposition fixed during optimization and optimize only the physical joint parameters shared by all Gaussians of the corresponding rigid part. Following the bidirectional consistency design of ArtMesh~\cite{yuan2026artmesh}, we adapt its mesh-based supervision to Gaussian geometry through complementary Gaussian-level and rendering-level constraints.

For either mapping direction, each source Gaussian center $\boldsymbol\mu_i$ is transported by the explicit joint transform $T$. Since the two states are reconstructed independently, we compare the transported Gaussian with a locally interpolated same-part target $(\bar{\boldsymbol\mu}_i,\bar{\mathbf a}_i)$, where $\mathbf a_i=[\mathbf c_i;\alpha_i]$ contains color and opacity. The Gaussian consistency separates geometry and feature agreement:
\begin{equation}
\begin{aligned}
    \mathcal L_{\mathrm{Gaus}}
    &=\lambda_{\mathrm{geo}}\mathcal L_{\mathrm{geo}}+\lambda_{\mathrm{feat}}\mathcal L_{\mathrm{feat}},\\
    \mathcal L_{\mathrm{geo}}
    &=\frac{1}{N}\sum_i
      \|T(\boldsymbol\mu_i)-\bar{\boldsymbol\mu}_i\|_2^2,\\
    \mathcal L_{\mathrm{feat}}
    &=\frac{1}{N}\sum_i
      \|\mathbf a_i-\bar{\mathbf a}_i\|_2^2,
\end{aligned}
\end{equation}
where $N$ is the number of sampled source Gaussians. The geometry term aligns the transported part with the target-state structure, while the feature term uses appearance consistency to disambiguate local geometric matches.

Rendering consistency complements this local 3D constraint with global multi-view evidence. We reuse the RGB-D rendering objective $\mathcal L_{\mathrm{render}}$ defined in Eq.~\eqref{eq:render_loss}, now evaluating the transported source Gaussians against the target-state observations and averaging over target views. This constrains the same articulation through color, image structure, and depth. The final optimization objective is
\begin{equation}
    \mathcal L_{\mathrm{joint}}
    =\lambda_{\mathrm{Gaus}}
    \mathcal L_{\mathrm{Gaus}}^{0\leftrightarrow1}
    +\lambda_{\mathrm{render}}
    \mathcal L_{\mathrm{render}}^{0\leftrightarrow1},
\end{equation}
where $0\!\leftrightarrow\!1$ denotes bidirectional consistency between the two observed states: state 0 Gaussians are transported by $T_k$ and evaluated against state 1, while state 1 Gaussians are transported by the analytic inverse $T_k^{-1}$ and evaluated against state 0. The Gaussian models and corresponding RGB-D observations provide the target supervision in each direction. These bidirectional constraints refine the part-level joint models to consistently explain the observed articulation across both states. Further implementation details are provided in the appendix.
\section{Experiments}
\label{sec:experiments}

\subsection{Experimental Setup}
\label{sec:exp_setup}
\paragraph{Datasets.}
We evaluate on four benchmarks spanning simple two-part objects and complex multi-part articulation. Articulate-100~\cite{yuan2026artmesh} contains 100 synthetic objects from 16 categories with multi-part. ArtGS-Multi~\cite{liu2025building} contains five synthetic objects with three to six movable parts, DTA-Multi~\cite{weng2024neural} contains two synthetic multi-part objects, and PARIS~\cite{liu2023paris} contains ten synthetic and two real-world two-part objects.

\vspace{-3pt}
\paragraph{Evaluation metrics.}
We follow the geometry and articulation metrics used by prior work~\cite{liu2025building}. \emph{Axis Ang} is the sign-invariant angular error between the predicted and ground-truth joint directions. For revolute joints, \emph{Axis Pos} is the shortest distance between the two axis lines, normalized by object scale. \emph{Part Motion} measures rotation-angle error in degrees for revolute joints and translation error in meters for prismatic joints. Geometry is evaluated by symmetric Chamfer distance on the static part (CD-s), movable parts (CD-m), and whole object (CD-w). Lower is better for all error metrics; the joint-type ablation additionally reports classification accuracy.

\subsection{Comparison with State of the Art}
\label{sec:main_comparison}
We compare StructArt with ArtGS~\cite{liu2025building}, GaussianArt~\cite{shen2026gaussianart}, and REArtGS++~\cite{wu2026reartgs++}. All methods are evaluated under the same geometry and articulation metrics, and failures receive a penalty. ArtGS and StructArt uses its predicted joint types throughout the comparison.

\paragraph{Results on Articulate-100.}
\emph{Quantitative results.}
Table~\ref{tab:part_count_results} reports the comparison results on Articulate-100 together with a breakdown by part count. Compared with existing approaches that jointly optimize Gaussian geometry, part segmentation, and articulation estimation, our method consistently achieves better performance in both geometric reconstruction and articulation estimation. The baseline results reveal complementary limitations of such coupled optimization. ArtGS often mispredicts joint types and fails to accurately reconstruct the geometry of both static and movable parts. GaussianArt reconstructs geometry comparatively well, yet its larger joint-axis and Part Motion errors indicate difficulty in recovering the underlying physical motion. Its better Axis Ang and Part Motion on 3-part objects come from a ground-truth prior: it uses ground-truth joint types in training and fixes the rotation of every prismatic part to zero. REArtGS++ incurs large kinematic and geometric errors on complex multi-part instances. In contrast, StructArt decouples reconstruction from motion estimation by first reconstructing and fixing high-quality part-aware Gaussians and then explicitly parameterizing and initializing the physical joint model from their cross-state structure. This separation limits the opportunity for geometric, segmentation, and kinematic errors to compensate for one another, leading to more accurate geometric reconstruction and lower joint estimation errors.

\begin{table}[t]
\centering
\caption{Quantitative results on the Articulate-100 benchmark grouped by part count. Parentheses give the number of objects. \textbf{Best}, \underline{second}. ArtGS and our method use their own predicted joint types. GaussianArt and REArtGS++ use ground-truth joint types in training and evaluation, respectively. For these two methods, a joint counts as revolute only if its predicted rotation exceeds $10^\circ$. A wrong joint type or a missing mesh receives a penalty.}
\label{tab:part_count_results}
\setlength{\tabcolsep}{2.5pt}
\resizebox{\linewidth}{!}{%
\begin{tabular}{llrrrrr}
\toprule
 & & 2 Parts (34) & 3 Parts (20) & 4--5 Parts (31) & 6+ Parts (15) & All (100) \\
\midrule
Axis Ang $\downarrow$
 & ArtGS & \underline{2.71} & 17.23 & 25.39 & 48.73 & 19.55 \\
 & GaussianArt & 5.87 & \textbf{1.78} & \underline{11.73} & \underline{7.72} & \underline{7.15} \\
 & REArtGS++ & 5.69 & 18.34 & 33.09 & 48.22 & 23.09 \\
 & \our{Ours} & \our{\textbf{0.10}} & \our{\underline{4.83}} & \our{\textbf{6.01}} & \our{\textbf{4.40}} & \our{\textbf{3.52}} \\
\midrule
Axis Pos $\downarrow$
 & ArtGS & \underline{0.50} & 2.88 & 4.04 & 10.00 & 3.27 \\
 & GaussianArt & 0.64 & \underline{0.21} & \underline{1.72} & \underline{0.39} & \underline{0.84} \\
 & REArtGS++ & 1.04 & 3.24 & 4.67 & 7.31 & 3.38 \\
 & \our{Ours} & \our{\textbf{0.01}} & \our{\textbf{0.02}} & \our{\textbf{1.26}} & \our{\textbf{0.03}} & \our{\textbf{0.39}} \\
\midrule
Part Motion $\downarrow$
 & ArtGS & \underline{5.33} & 28.88 & 41.37 & 84.02 & 33.02 \\
 & GaussianArt & 22.66 & \textbf{6.52} & \underline{17.72} & \underline{10.55} & \underline{16.08} \\
 & REArtGS++ & 11.63 & 31.11 & 54.05 & 74.48 & 38.10 \\
 & \our{Ours} & \our{\textbf{0.11}} & \our{\underline{13.59}} & \our{\textbf{11.70}} & \our{\textbf{7.61}} & \our{\textbf{7.52}} \\
\midrule
CD-s $\downarrow$
 & ArtGS & 2.86 & 68.78 & 35.79 & 104.47 & 41.49 \\
 & GaussianArt & \underline{1.22} & \underline{1.36} & \underline{1.44} & \underline{1.48} & \underline{1.36} \\
 & REArtGS++ & 3.34 & 48.96 & 62.42 & 82.70 & 42.68 \\
 & \our{Ours} & \our{\textbf{0.98}} & \our{\textbf{1.21}} & \our{\textbf{1.18}} & \our{\textbf{1.30}} & \our{\textbf{1.14}} \\
\midrule
CD-m $\downarrow$
 & ArtGS & 30.86 & 88.39 & 124.01 & 178.21 & 93.34 \\
 & GaussianArt & \underline{6.64} & \textbf{6.36} & \underline{4.22} & \underline{10.07} & \underline{6.35} \\
 & REArtGS++ & 35.21 & 74.31 & 136.92 & 146.54 & 91.26 \\
 & \our{Ours} & \our{\textbf{0.67}} & \our{\underline{6.54}} & \our{\textbf{3.40}} & \our{\textbf{6.84}} & \our{\textbf{3.62}} \\
\midrule
CD-w $\downarrow$
 & ArtGS & \underline{1.06} & \underline{1.70} & 33.74 & 69.07 & 21.52 \\
 & GaussianArt & 1.84 & 2.33 & \underline{1.74} & \underline{3.17} & \underline{2.11} \\
 & REArtGS++ & 3.97 & 4.01 & 52.93 & 38.71 & 24.37 \\
 & \our{Ours} & \our{\textbf{0.98}} & \our{\textbf{1.41}} & \our{\textbf{1.40}} & \our{\textbf{2.52}} & \our{\textbf{1.42}} \\
\bottomrule
\end{tabular}%
}
\end{table}

\begin{figure}[t]
    \centering
    \includegraphics[width=\columnwidth]{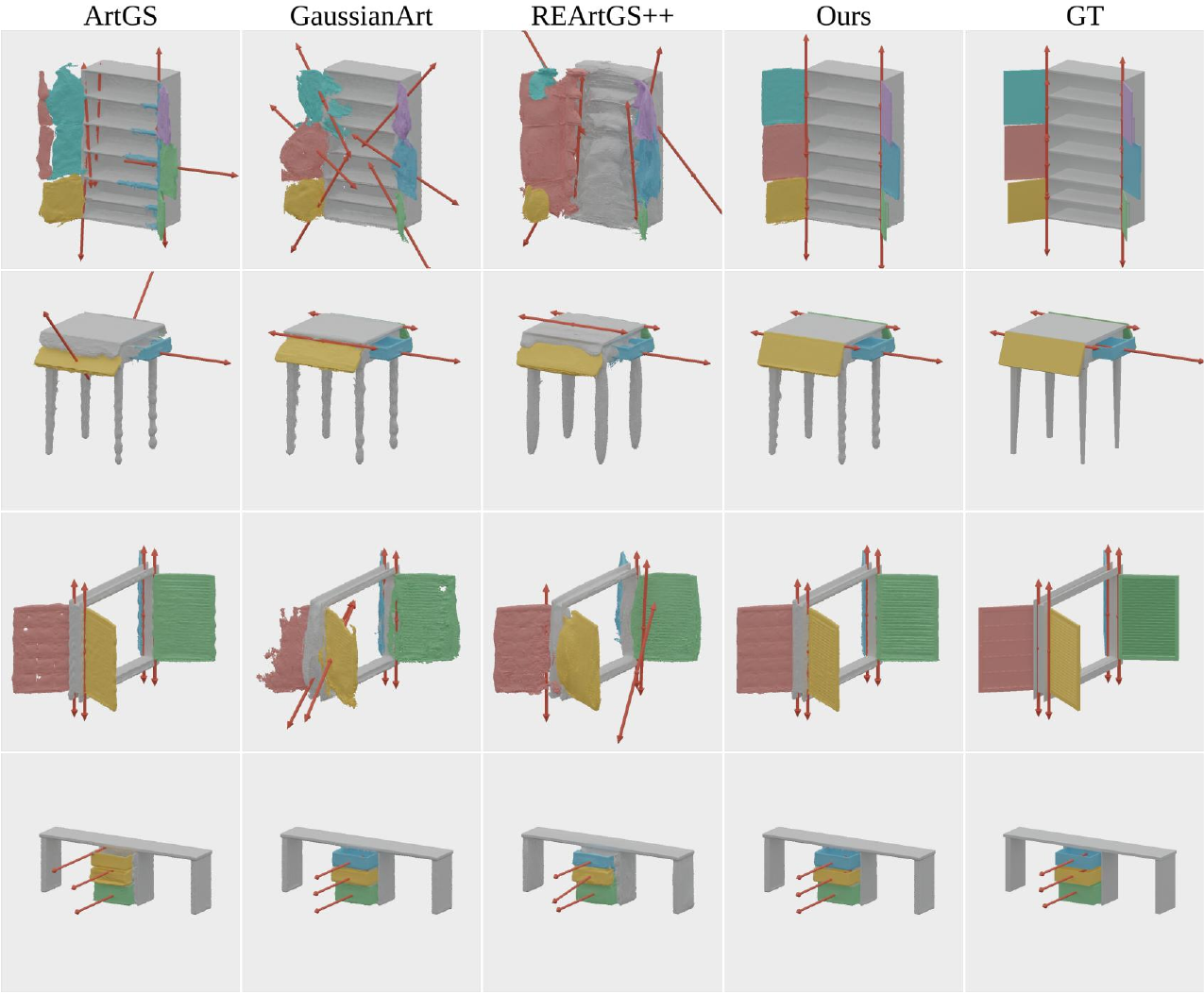}
    \caption{Qualitative comparison on Articulate-100. StructArt closely matches GT in both part geometry and joint axes, whereas the baselines show fragmented or distorted parts and misplaced axes on several objects.}
    \label{fig:articulate100_qualitative}
\end{figure}

\emph{Qualitative results.}
We further provide qualitative comparisons in Fig.~\ref{fig:articulate100_qualitative} to better visualize the reconstruction and articulation results. Across multi-part objects containing both revolute and prismatic joints, StructArt recovers coherent static and movable geometry together with reliable joint motion. By comparison, the coupled baselines frequently produce fragmented or distorted parts, cross-part interference, or inconsistent joint axes. These examples visually corroborate the advantage of separating dense reconstruction from structure-guided kinematic estimation.

\vspace{-5pt}
\paragraph{Results on DTA-Multi, ArtGS-Multi and PARIS.}
Table~\ref{tab:multi_benchmark_results} summarizes the results on three additional benchmarks. StructArt achieves strong overall performance on DTA-Multi and ArtGS-Multi, consistently reducing kinematic errors while preserving accurate static-part, movable-part, and whole-object geometry for both revolute and prismatic joints. It also remains competitive on both the synthetic and real-world PARIS datasets, demonstrating the generalization of our decoupled geometry and motion estimation across benchmarks. Please refer to the supplementary material for more results.

\begin{table}[t]
\centering
\caption{Quantitative comparison on DTA-Multi, ArtGS-Multi, and PARIS dataset. Results are reported separately for revolute (Rev) and prismatic (Pri) joints. \textbf{Best}, \underline{second}.}
\label{tab:multi_benchmark_results}
\setlength{\tabcolsep}{5pt}
\renewcommand{\arraystretch}{1.05}
\resizebox{\linewidth}{!}{%
\begin{tabular}{l cc cc cc}
\toprule
 & \multicolumn{2}{c}{Axis Ang\,$\downarrow$}
 & \multicolumn{2}{c}{Axis Pos\,$\downarrow$}
 & \multicolumn{2}{c}{Part Motion\,$\downarrow$} \\
\midrule
\textit{DTA-Multi (2)}
 & Rev (2) & Pri (1)
 & Rev (2) & Pri (1)
 & Rev (2) & Pri (1) \\
ArtGS
 & \textbf{0.02} & 0.06
 & \textbf{0.01} & --
 & \textbf{0.02} & \textbf{0.00} \\
GaussianArt
 & 0.20 & \textbf{0.02}
 & \textbf{0.01} & --
 & 0.19 & \textbf{0.00} \\
REArtGS++
 & 0.43 & 0.09
 & \underline{0.63} & --
 & 6.81 & \textbf{0.00} \\
Ours
 & \cellcolor{lightblue}\underline{0.03}
 & \cellcolor{lightblue}\underline{0.04}
 & \cellcolor{lightblue}\textbf{0.01}
 & \cellcolor{lightblue}--
 & \cellcolor{lightblue}\underline{0.11}
 & \cellcolor{lightblue}\textbf{0.00} \\
\midrule
\textit{ArtGS-Multi (5)}
 & Rev (4) & Pri (3)
 & Rev (4) & Pri (3)
 & Rev (4) & Pri (3) \\
ArtGS
 & \textbf{0.04} & \textbf{0.13}
 & \textbf{0.01} & --
 & \textbf{0.13} & \textbf{0.00} \\
GaussianArt
 & 12.55 & \underline{0.21}
 & \underline{0.20} & --
 & 16.90 & \textbf{0.00} \\
REArtGS++
 & 8.57 & 5.37
 & 0.73 & --
 & 14.80 & \underline{0.04} \\
Ours
 & \cellcolor{lightblue}\underline{0.08}
 & \cellcolor{lightblue}\textbf{0.13}
 & \cellcolor{lightblue}\textbf{0.01}
 & \cellcolor{lightblue}--
 & \cellcolor{lightblue}\underline{0.21}
 & \cellcolor{lightblue}\textbf{0.00} \\
\midrule
\textit{PARIS-Syn (10)}
 & Rev (8) & Pri (2)
 & Rev (8) & Pri (2)
 & Rev (8) & Pri (2) \\
PARIS
 & 9.64 & 0.16
 & 1.83 & --
 & 75.65 & \textbf{0.00} \\
ArtGS
 & \underline{0.04} & \underline{0.08}
 & \textbf{0.00} & --
 & \underline{0.04} & \textbf{0.00} \\
GaussianArt
 & 0.31 & \textbf{0.03}
 & \underline{0.01} & --
 & 0.24 & \textbf{0.00} \\
REArtGS++
 & \textbf{0.02} & 0.65
 & \underline{0.01} & --
 & \textbf{0.02} & \textbf{0.00} \\
Ours
 & \cellcolor{lightblue}0.06
 & \cellcolor{lightblue}\underline{0.08}
 & \cellcolor{lightblue}\textbf{0.00}
 & \cellcolor{lightblue}--
 & \cellcolor{lightblue}0.10
 & \cellcolor{lightblue}\underline{0.04} \\
\midrule
\textit{PARIS-Real (2)}
 & Rev (1) & Pri (1)
 & Rev (1) & Pri (1)
 & Rev (1) & Pri (1) \\
PARIS
 & 2.76 & 17.70
 & 0.50 & --
 & 4.43 & 0.17 \\
ArtGS
 & 2.05 & \underline{3.65}
 & 0.46 & --
 & \underline{1.93} & \textbf{0.04} \\
GaussianArt
 & \textbf{1.47} & \textbf{3.20}
 & 0.53 & --
 & \textbf{1.33} & 0.15 \\
REArtGS++
 & \underline{1.87} & 16.56
 & \underline{0.42} & --
 & 2.30 & 0.25 \\
Ours
 & \cellcolor{lightblue}2.06
 & \cellcolor{lightblue}4.78
 & \cellcolor{lightblue}\textbf{0.37}
 & \cellcolor{lightblue}--
 & \cellcolor{lightblue}1.97
 & \cellcolor{lightblue}\underline{0.06} \\
\bottomrule
\end{tabular}%
}
\end{table}

\subsection{Ablation Studies}
\label{sec:ablations}
We conduct all ablations on Articulate-100, the largest and most diverse of the four benchmarks. The studies examine structural joint-type prediction and explicit articulation modeling. Within each study, the reconstructed part Gaussians are fixed, and only the stated factor is changed. Please refer to the supplementary material for additional ablation studies.

\vspace{-5pt}
\paragraph{Structural reasoning for joint-type prediction.}
To evaluate the effectiveness of our structural reasoning for joint-type prediction, we construct three controlled variants. In \textbf{\emph{w/o principal-structure matching}}, we remove principal-axis canonicalization and directly match the two state-wise part Gaussians by nearest neighbors in the world coordinate system. \textbf{\emph{w/o robust rigid fitting}} replaces correspondence-based rigid fitting with a coarse transformation computed directly from the selected principal frames and part centers. In \textbf{\emph{w/o rigid-translation competition}}, we remove the translation-only hypothesis and predict revolute motion when the rotation estimated by the rigid fit exceeds $10^\circ$. We also compare with the ArtGS warm-up strategy~\cite{liu2025building}, which optimizes a free transformation $(R,t)$ from an identity initialization and then determines the joint type by thresholding the optimized rotation.

\begin{table}[t]
    \centering
    \caption{Ablation of joint-type prediction on Articulate-100. \textbf{Best}, \underline{second}.}
    \label{tab:joint_type_ablation}
    \setlength{\tabcolsep}{2.5pt}
    \renewcommand{\arraystretch}{1}
    \begin{tabular}{lc}
        \toprule
        Setting & Joint Type Acc. (\%) $\uparrow$ \\
        \midrule
        w/o principal-structure matching & 94.43 \\
        w/o robust rigid fitting & \underline{94.77} \\
        w/o rigid-translation competition & 63.76 \\
        ArtGS Warm-up strategy~\cite{liu2025building} & 87.46 \\
        \textbf{Ours} & \textbf{98.95} \\
        \bottomrule
    \end{tabular}
    \vspace{-10pt}
\end{table}

As shown in Table~\ref{tab:joint_type_ablation}, the full model provides the most reliable joint-type prediction. Canonical matching and robust fitting improve the quality of cross-state motion evidence, while the pronounced degradation without hypothesis competition confirms that directly testing whether rotation is necessary is critical for distinguishing revolute from prismatic motion. This structural comparison is also more robust than inferring the type from an unconstrained transformation learned during warm-up.

\vspace{-5pt}
\paragraph{Kinematic representation and parameter initialization.}
To evaluate the roles of explicit kinematic representation and structure-guided initialization, we compare a free rigid transformation with our explicit, type-specific joint parameterization under generic and structure-guided initializations. The four settings pair the implicit model with identity or structure-guided initialization and the explicit model with default or structure-guided initialization; joint types, reconstructed Gaussians, and optimization objectives remain fixed.

\begin{table}[t]
    \centering
    \caption{Ablation of kinematic representation and parameter initialization on Articulate-100. \textbf{Best}, \underline{second}.}
    \label{tab:motion_parameterization_ablation}
    \setlength{\tabcolsep}{2.5pt}
    \renewcommand{\arraystretch}{1.08}
    \resizebox{\linewidth}{!}{%
    \begin{tabular}{cllccc}
        \toprule
        \textbf{Setting}
        & \textbf{Representation}
        & \textbf{Initialization}
        & \textbf{Axis Ang} $\downarrow$
        & \textbf{Axis Pos} $\downarrow$
        & \textbf{Part Motion} $\downarrow$ \\
        \midrule
        1 & Implicit & Identity & 13.195 & 0.899 & 20.198 \\
        2 & Implicit & Structure-guided & 7.471 & \underline{0.453} & \underline{9.953} \\
        3 & Explicit & Default & \underline{5.031} & 0.781 & 16.509 \\
        \textbf{Ours} & \textbf{Explicit} & \textbf{Structure-guided} & \textbf{3.523} & \textbf{0.385} & \textbf{7.524} \\
        \bottomrule
    \end{tabular}}
    \vspace{-5pt}
\end{table}
As shown in Table~\ref{tab:motion_parameterization_ablation}, structure-guided initialization substantially improves the implicit representation over identity initialization, while explicit kinematics also reduces all errors relative to the implicit identity baseline. Structure-guided initialization provides a more reliable starting point, whereas explicit kinematic constraints suppress implausible rotation-translation compensation during optimization. Combining both yields joint axes that are consistently closest to the ground truth, further demonstrating their complementary roles in articulation optimization.
\section{Conclusion}
We introduced StructArt, a dense-to-structural approach to physical articulation inference from two-state multi-view RGB-D observations. Rather than estimating motion directly within a dense reconstruction, StructArt retains part-aware Gaussians as detailed state-wise geometry and abstracts them into compact principal structures for cross-state matching and joint-type prediction. The recovered motion evidence initializes an explicit revolute or prismatic model, whose physical parameters are optimized through bidirectional Gaussian and rendering consistency with geometry fixed. Experiments across Articulate-100, DTA-Multi, ArtGS-Multi, and PARIS demonstrate substantial gains in movable-part geometry and joint estimation in large-scale and multi-part settings, competitive performance on synthetic PARIS, and 98.95\% joint-type accuracy on Articulate-100; controlled ablations further validate the contributions of structural matching, explicit parameterization, and bidirectional consistency. 

\clearpage
{
    \small
    \bibliographystyle{ieeenat_fullname}
    \bibliography{main}
}

\clearpage
\setcounter{page}{1}
\maketitlesupplementary

\setcounter{section}{0}
\setcounter{table}{0}
\setcounter{figure}{0}
\setcounter{equation}{0}
\renewcommand{\thesection}{\Alph{section}}
\renewcommand{\thetable}{S\arabic{table}}
\renewcommand{\thefigure}{S\arabic{figure}}
\renewcommand{\theequation}{S\arabic{equation}}
\renewcommand{\theHsection}{S\Alph{section}}
\renewcommand{\theHtable}{S\arabic{table}}
\renewcommand{\theHfigure}{S\arabic{figure}}
\renewcommand{\theHequation}{S\arabic{equation}}
\def\theHalgorithm{S\arabic{algorithm}}

In this supplementary material, we provide additional details and analyses of our method. We first present the implementation details and evaluation protocol in Section~\ref{sec:implementation}. Section~\ref{sec:supp_ablation} provides additional ablations of the bidirectional consistency objective and revolute-joint initialization. In Section~\ref{sec:supp_experimental}, we report additional quantitative and qualitative results and demonstrate the reconstructed articulated assets in physics simulation. Finally, Section~\ref{sec:supp_failure} discusses representative failure cases and limitations.

\section{Implementation Details}
\label{sec:implementation}

\paragraph{Part-aware Gaussian geometry.}
We independently reconstruct the two observed states from their multi-view RGB-D observations. For each state, we first optimize only the Gaussian geometry and appearance for 15,000 iterations using the RGB-D rendering objective. We then use multi-view part-mask supervision to optimize the part weights for an additional 10,000 iterations, yielding the final part-aware representation. Once this stage is complete, the Gaussian geometry, appearance, and part assignments are frozen and used as fixed observations for all subsequent articulation inference.

\paragraph{Principal-frame alignment.}
For state 0, we express the Gaussian centers of part $k$ in canonical coordinates
\begin{equation}
    \bar{\mathbf z}^0_{k,i}=\operatorname{diag}(\mathbf e_k^0)^{-1}\,\mathbf U_k^{0\top}\big(\boldsymbol\mu^0_{k,i}-\mathbf o_k^0\big),
\end{equation}
where $\mathbf e_k^0$ contains the spatial extents along the principal axes. The canonical coordinates $\bar{\mathbf z}^1_{k,j}$ of state 1 are defined analogously. Since the principal axes are defined only up to sign and, for similar variances, up to order, we model the relation between the two frames as an unknown signed permutation $\mathbf Q\in\mathcal Q$, $|\mathcal Q|=48$. Each candidate $\mathbf Q$ induces nearest-neighbor correspondences $j_{\mathbf Q}(i)$ between $\bar{\mathbf z}^0_{k,i}$ and $\mathbf Q^{\top}\bar{\mathbf z}^1_{k,j}$, to which we fit a robust Kabsch fitting $(\mathbf R_{\mathbf Q},\mathbf t_{\mathbf Q})$. We select the candidate whose correspondences are best explained by a single rigid motion:
\begin{equation}
\begin{aligned}
    r_{k,i}(\mathbf Q)&=\big\|\mathbf R_{\mathbf Q}\boldsymbol\mu^0_{k,i}+\mathbf t_{\mathbf Q}-\boldsymbol\mu^1_{k,j_{\mathbf Q}(i)}\big\|_2,\\
    \mathbf Q_k^\star&=\arg\min_{\mathbf Q\in\mathcal Q}\;\operatorname{avg}_\rho\big(\{r_{k,i}(\mathbf Q)\}_i\big),
\end{aligned}
\end{equation}
where $r_{k,i}(\mathbf Q)$ is the rigid residual of the $i$-th correspondence and $\operatorname{avg}_\rho(\cdot)$ averages the smallest $\rho$ fraction of its arguments, with $\rho$ the retention ratio. The selected correspondences form the pseudo-correspondence set $\mathcal C_k=\{(\mathbf x^0_{k,i},\mathbf x^1_{k,i})\}$, with $\mathbf x^0_{k,i}=\boldsymbol\mu^0_{k,i}$ and $\mathbf x^1_{k,i}=\boldsymbol\mu^1_{k,j_{\mathbf Q_k^\star}(i)}$. The transform $(\mathbf R_{\mathbf Q_k^\star},\mathbf t_{\mathbf Q_k^\star})$ serves as the subsequent unconstrained rigid hypothesis $(\widehat{\mathbf R}_k,\widehat{\mathbf t}_k)$.

\paragraph{Joint-parameter initialization.}
Given the cross-state pseudo-correspondences, we construct an unconstrained rigid hypothesis and a translation-only hypothesis. The former estimates the part-level rotation and translation using robust Kabsch fitting, while the latter estimates a shared displacement from the correspondence displacements. Robust Kabsch mitigates sparse correspondence errors through residual-based outlier rejection, but cannot identify globally consistent yet incorrect correspondence patterns. For a symmetric part, repeated or nearly equal covariance eigenvalues make the principal axes ambiguous, so the two states may be aligned through different symmetry-equivalent principal frames. The resulting pseudo-correspondences can remain mutually consistent and survive robust fitting even though they connect the wrong symmetric regions. Kabsch then returns an erroneous $(R,t)$, whose axis-angle decomposition may produce a catastrophic revolute initialization.

For the configuration reported in the main paper, each predicted revolute joint is initialized from the part-base boundary structure described in Sec.~\ref{sec:joint_initialization}. To further investigate the instability associated with relying on a single initialization cue, we additionally explore a structure-conditioned strategy that selects between the robust Kabsch and part-base boundary candidates using the observability of the boundary support. Specifically, we normalize the boundary extent by the movable-part scale and compute its line-likeness as $(\lambda_1-\lambda_2)/\lambda_1$ from the two largest covariance eigenvalues. If the support is sufficiently extended and predominantly one-dimensional, we initialize $(\mathbf p,\mathbf d,\theta)$ from the boundary-fitted axis and its geometric angle search. Otherwise, the local axis is considered ill-conditioned and we retain the parameters decomposed from the robust Kabsch hypothesis. Selecting the initialization cue according to the observed structural pattern reduces the risk of catastrophic estimates caused by either individual initializer. Such extreme initializations can trap subsequent refinement in poor local optima from which it is difficult to recover. Section~\ref{sec:supp_initializer_ablation} evaluates this structure-conditioned initialization strategy against the two fixed alternatives.

\paragraph{Explicit joint-parameter optimization.}
Starting from the selected initialization, we optimize only the explicit parameters of each movable part: $(\mathbf p,\mathbf d,\theta)$ for a revolute joint or $(\mathbf u,s)$ for a prismatic joint. We run Adam for 30,000 iterations, weighting the bidirectional Gaussian and RGB-D rendering consistency terms equally. The rotation angle uses a learning rate of $10^{-2}$, while the remaining joint variables use $10^{-3}$. We report the final checkpoint rather than selecting an iteration using ground-truth articulation.

\paragraph{Evaluation protocol.}
ArtGS and StructArt are evaluated using the joint types predicted by their respective inference procedures. GaussianArt uses ground-truth joint types in training, and REArtGS++ uses them in its evaluation. For these two methods, we label a joint as revolute only if its predicted rotation exceeds $10^\circ$, following the joint-type rule of ArtGS. An object with a wrong joint type receives the maximum error for each joint metric: $90^\circ$ for Axis Ang, $10$ for Axis Pos, and $180^\circ$ for Part Motion. An object without a reconstructed mesh receives a CD of $500$. All errors are clipped at these values. Axis Pos is defined only for revolute joints, so prismatic joints are excluded from its mean.

\section{Additional Ablation Studies}
\label{sec:supp_ablation}

\subsection{Bidirectional Gaussian and rendering consistency.}
To evaluate the effectiveness of bidirectional consistency for joint refinement, we ablate its constituent consistency objectives and bidirectional design. Gaussian consistency aligns transported Gaussian geometry and appearance with the opposite-state reconstruction, whereas rendering consistency aligns rendered color and depth with the observations. Specifically, we evaluate bidirectional rendering consistency alone, bidirectional Gaussian consistency alone, their forward-only combination, and our complete bidirectional combination.

\begin{table}[t]
    \centering
    \caption{Ablation of consistency objectives and transition directions on Articulate-100 using predicted joint types, object-level macro averaging, and the failure penalty. \textbf{Best}, \underline{second}; rankings are determined before rounding.}
    \label{tab:loss_ablation}
    \resizebox{\columnwidth}{!}{%
    \begin{tabular}{llccc}
        \toprule
        Loss
        & Type
        & Axis Ang $\downarrow$
        & Axis Pos $\downarrow$
        & Part Motion $\downarrow$ \\
        \midrule
        Rendering only & bidirectional & 4.74 & \textbf{0.38} & 9.01 \\
        Gaussian only & bidirectional & 7.30 & 0.45 & 7.79 \\
        Gaussian + rendering & forward & \underline{4.48} & 0.39 & \textbf{7.39} \\
        \textbf{Gaussian + rendering (Ours)} & \textbf{bidirectional} & \textbf{3.52} & \underline{0.39} & \underline{7.52} \\
        \bottomrule
    \end{tabular}}
\end{table}

As shown in Table~\ref{tab:loss_ablation}, the full objective achieves the lowest Axis Ang and lower Part Motion than either constraint alone, confirming that Gaussian-space and RGB-D evidence are complementary. Compared with the forward-only combination, bidirectional refinement reduces Axis Ang from 4.48 to 3.52, although Part Motion increases slightly from 7.39 to 7.52. Overall, the full setting achieves the best Axis Ang while remaining competitive in Axis Pos and Part Motion, indicating that bidirectional consistency primarily stabilizes joint-axis recovery while maintaining competitive motion accuracy.

\subsection{Ablation of revolute joint initialization.}
\label{sec:supp_initializer_ablation}

To evaluate the structure-conditioned initialization described above, we compare three ways of initializing the explicit revolute parameters before consistency refinement. 
With \textbf{robust Kabsch} initialization, we first fit a rigid transformation $(\mathbf R,\mathbf t)$ to the cross-state pseudo-correspondences and subsequently decompose the fitted transformation into an axis point, axis direction, and rotation angle. \textbf{Boundary} initialization always fits the axis to the approximately stationary part-base interface and estimates the angle by geometric alignment. \textbf{Structure-conditioned} initialization strategy constructs both candidates and uses the boundary estimate when eigendecomposition of the low-motion part-base support reveals a sufficiently extended, line-like structure; otherwise, it retains the robust Kabsch estimate.

We refer to a joint as boundary-observable when the low-motion support at the part-base interface has sufficient spatial extent and a dominant principal direction under eigendecomposition. In this case, the support forms a stable line from which the revolute axis can be estimated. The boundary is considered unobservable when this support is too compact, scattered, or lacks a clear principal direction, making a line fitted to the boundary geometrically ill-conditioned.

\begin{table}[t]
\centering
\caption{Initialization-only ablation of revolute joint initialization on Articulate-100. \textbf{Best}, \underline{second}.}
\label{tab:supp_initializer_ablation}
\setlength{\tabcolsep}{3pt}
\renewcommand{\arraystretch}{1.05}
\resizebox{\linewidth}{!}{%
\begin{tabular}{lccc}
\toprule
Initializer
 & Axis Ang $\downarrow$
 & Axis Pos $\downarrow$
 & Part Motion $\downarrow$ \\
\midrule
Kabsch
 & 23.86 & 0.80 & 71.63 \\
Boundary
& \underline{7.81} & \textbf{0.19} & \underline{15.08} \\
Structure-conditioned
& \textbf{2.79} & \underline{0.31} & \textbf{8.71} \\
\bottomrule
\end{tabular}%
}
\end{table}

\begin{table}[t]
\centering
\caption{Initializer performance within the two groups determined by boundary observability on Articulate-100. \textbf{Best} within each group.}
\label{tab:supp_initializer_observability}
\setlength{\tabcolsep}{3pt}
\renewcommand{\arraystretch}{1.05}
\resizebox{\linewidth}{!}{%
\begin{tabular}{llccc}
\toprule
Selector group
 & Candidate
 & Axis Ang $\downarrow$
 & Axis Pos $\downarrow$
 & Part Motion $\downarrow$ \\
\midrule
Boundary-observable
 & Kabsch & 29.94 & 0.78 & 86.87 \\
 (84 joints) & Boundary & \textbf{2.30} & \textbf{0.16} & \textbf{7.61} \\
\midrule
Boundary-unobservable
 & Kabsch & \textbf{5.20} & 0.78 & \textbf{19.95} \\
(22 joints) & Boundary & 27.27 & \textbf{0.39} & 45.72 \\
\bottomrule
\end{tabular}%
}
\end{table}

\begin{table}[t]
\centering
\caption{Joint-refinement results on Articulate-100 grouped by part count. \textbf{Best}, \underline{second}; rankings are determined before rounding.}
\label{tab:supp_initializer_refined_by_parts}
\setlength{\tabcolsep}{4pt}
\resizebox{\linewidth}{!}{%
\begin{tabular}{llrrrrr}
\toprule
 & & 2 Parts & 3 Parts & 4--5 Parts & 6+ Parts & All \\
\midrule
Axis Ang $\downarrow$
 & Kabsch & 8.04 & 14.93 & 11.77 & 6.77 & 10.38 \\
 & Boundary & \underline{0.10} & \underline{4.83} & \textbf{6.01} & \underline{4.40} & \underline{3.52} \\
 & Structure-conditioned & \textbf{0.10} & \textbf{4.81} & \underline{6.01} & \textbf{0.36} & \textbf{2.91} \\
\midrule
Axis Pos $\downarrow$
 & Kabsch & 0.03 & 1.37 & 1.90 & 0.84 & 0.96 \\
 & Boundary & \textbf{0.01} & \textbf{0.02} & \textbf{1.26} & \textbf{0.03} & \textbf{0.39} \\
 & Structure-conditioned & \underline{0.01} & \underline{0.03} & \underline{1.29} & \underline{0.14} & \underline{0.41} \\
\midrule
Part Motion $\downarrow$
 & Kabsch & 15.94 & 48.71 & 29.86 & 20.49 & 27.50 \\
 & Boundary & \underline{0.11} & \textbf{13.59} & \textbf{11.70} & \underline{7.61} & \underline{7.52} \\
 & Structure-conditioned & \textbf{0.08} & \underline{13.60} & \underline{13.14} & \textbf{2.72} & \textbf{7.22} \\
\bottomrule
\end{tabular}%
}
\end{table}

Tables~\ref{tab:supp_initializer_ablation} and~\ref{tab:supp_initializer_observability} show that the two fixed initializers are complementary. Boundary initialization is substantially more accurate in Axis Ang and Part Motion when a stable line-like part-base support is observable, whereas Kabsch is more reliable when this cue is unavailable. Selecting between them reduces the overall initialization errors to 2.79 in Axis Ang and 8.71 in Part Motion, while boundary-only initialization retains the lowest Axis Pos error because it places the axis near the articulation boundary. The refined results in Table~\ref{tab:supp_initializer_refined_by_parts} further show that using boundary initialization parameters for boundary-observable joints consistently improves articulation accuracy over Kabsch-only across all part-count groups, reducing the overall Axis Ang, Axis Pos, and Part Motion errors from 10.38, 0.96, and 27.50 to 2.91, 0.41, and 7.22, respectively. These results demonstrate that boundary observability provides an effective structural cue for avoiding unreliable Kabsch estimates. Since the gains over boundary-only initialization are not uniform across metrics and part-count groups, the main-paper configuration (Sec.~\ref{sec:joint_initialization}) retains the boundary initializer for a simpler pipeline.

\subsection{Qualitative results for kinematic representation and parameter initialization.}
\begin{figure}[t]
  \centering
  \includegraphics[width=\linewidth]{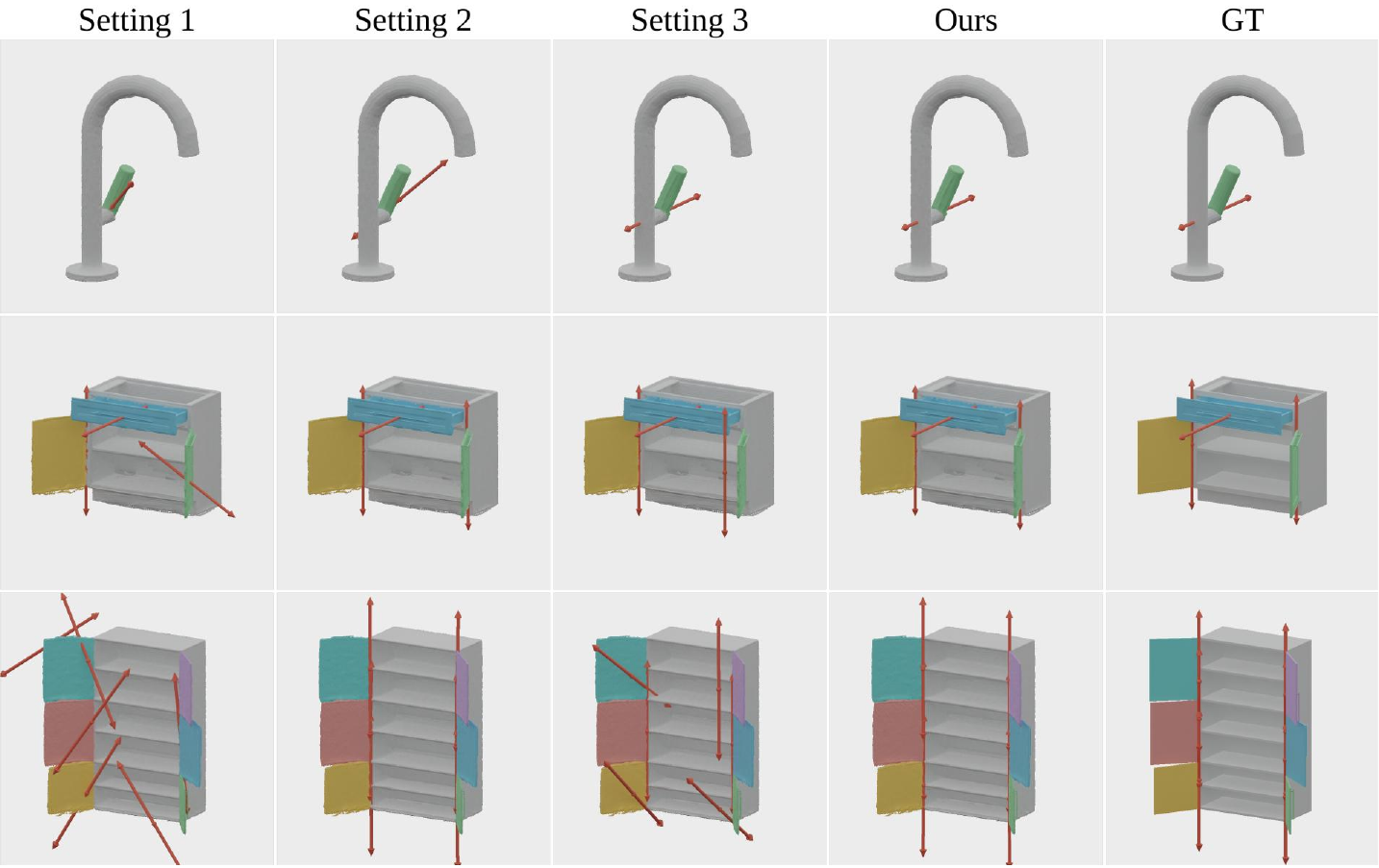}
  \caption{\textbf{Qualitative ablation of kinematic representation and initialization.}
  Settings 1-3 correspond to the variants in
  Table~\ref{tab:motion_parameterization_ablation} of the main paper: implicit representation
  with identity initialization, implicit representation with structure-guided
  initialization, and explicit representation with default initialization,
  respectively. Red arrows denote the estimated joint axes. Combining
  explicit kinematic parameterization with structure-guided
  initialization (Ours) produces joint estimates that most closely agree
  with the ground truth.}
  \label{fig:motion_parameterization_ablation}
\end{figure}

We also provide the qualitative results (Fig.~\ref{fig:motion_parameterization_ablation}) for the kinematic representation and parameter initialization ablation presented in Sec.~\ref{sec:ablations} and Table~\ref{tab:motion_parameterization_ablation} of the main paper.

\section{Additional Experimental Results}
\label{sec:supp_experimental}

\subsection{Quantitative Results}
\label{sec:supp_quantitative}

Table~\ref{tab:supp_multi_geometry} complements the geometry results omitted from Table~\ref{tab:multi_benchmark_results} of the main paper on the DTA-Multi, ArtGS-Multi and PARIS datasets. We retain the same evaluation protocol and report static-part, movable-part, and whole-object Chamfer distances separately for revolute and prismatic subsets.

\begin{table}[t]
\centering
\caption{Additional geometry comparison on DTA-Multi, ArtGS-Multi, and PARIS. Results are reported separately for revolute (Rev) and prismatic (Pri) joints. Chamfer distances are multiplied by $10^3$. \textbf{Best}, \underline{second}.}
\label{tab:supp_multi_geometry}
\setlength{\tabcolsep}{5pt}
\renewcommand{\arraystretch}{1.05}
\resizebox{\linewidth}{!}{%
\begin{tabular}{l cc cc cc}
\toprule
 & \multicolumn{2}{c}{CD-s $\downarrow$}
 & \multicolumn{2}{c}{CD-m $\downarrow$}
 & \multicolumn{2}{c}{CD-w $\downarrow$} \\
\midrule
\textit{DTA-Multi (2)}
 & Rev (2) & Pri (1)
 & Rev (2) & Pri (1)
 & Rev (2) & Pri (1) \\
ArtGS
 & \textbf{0.71} & \textbf{0.80}
 & \underline{0.16} & \textbf{0.27}
 & \textbf{0.85} & \textbf{0.96} \\
GaussianArt
 & 0.92 & -- & 11.55 & -- & 4.10 & -- \\
REArtGS++
 & 4.84 & 4.67 & 2.15 & \underline{2.45} & 4.87 & 3.79 \\
Ours
 & \cellcolor{lightblue}\underline{0.81}
 & \cellcolor{lightblue}\underline{0.82}
 & \cellcolor{lightblue}\textbf{0.14}
 & \cellcolor{lightblue}\textbf{0.27}
 & \cellcolor{lightblue}\underline{0.92}
 & \cellcolor{lightblue}\underline{0.97} \\
\midrule
\textit{ArtGS-Multi (5)}
 & Rev (4) & Pri (3)
 & Rev (4) & Pri (3)
 & Rev (4) & Pri (3) \\
ArtGS
 & \textbf{0.90} & 0.81
 & \underline{0.17} & 6.56
 & \textbf{0.93} & \textbf{0.85} \\
GaussianArt
 & 1.50 & \textbf{0.74}
 & 13.09 & \textbf{1.04}
 & 4.60 & 0.91 \\
REArtGS++
 & 3.81 & 1.71 & 18.31 & 40.95 & 3.68 & 1.57 \\
Ours
 & \cellcolor{lightblue}\underline{1.00}
 & \cellcolor{lightblue}\underline{0.76}
 & \cellcolor{lightblue}\textbf{0.14}
 & \cellcolor{lightblue}\underline{1.51}
 & \cellcolor{lightblue}\underline{1.10}
 & \cellcolor{lightblue}\underline{0.90} \\
\midrule
\textit{PARIS-Syn (10)}
 & Rev (8) & Pri (2)
 & Rev (8) & Pri (2)
 & Rev (8) & Pri (2) \\
PARIS
 & 6.48 & 7.03 & 48.79 & 92.35 & 4.48 & 7.28 \\
ArtGS
 & 3.05 & 3.94
 & \textbf{0.47} & 1.05
 & \underline{2.47} & \underline{2.93} \\
GaussianArt
 & \underline{2.91} & \textbf{3.24}
 & 21.77 & \textbf{0.67}
 & 8.30 & \textbf{2.85} \\
REArtGS++
 & 5.77 & 4.99 & 1.96 & 16.42 & 5.76 & 4.05 \\
Ours
 & \cellcolor{lightblue}\textbf{2.45}
 & \cellcolor{lightblue}\underline{3.37}
 & \cellcolor{lightblue}\underline{0.95}
 & \cellcolor{lightblue}\underline{0.95}
 & \cellcolor{lightblue}\textbf{2.27}
 & \cellcolor{lightblue}2.98 \\
\midrule
\textit{PARIS-Real (2)}
 & Rev (1) & Pri (1)
 & Rev (1) & Pri (1)
 & Rev (1) & Pri (1) \\
PARIS
 & 38.82 & 75.75 & 132.93 & 520.83 & 20.91 & 67.05 \\
ArtGS
 & \underline{1.75} & \textbf{4.35}
 & 0.93 & 52.59
 & \textbf{1.19} & \textbf{2.64} \\
GaussianArt
 & 3.00 & 6.29
 & \textbf{0.66} & \textbf{7.43}
 & 2.47 & 6.25 \\
REArtGS++
 & 3.27 & 13.38 & 2.25 & 278.63 & 3.00 & \underline{5.07} \\
Ours
 & \cellcolor{lightblue}\textbf{1.35}
 & \cellcolor{lightblue}\underline{5.40}
 & \cellcolor{lightblue}\underline{0.79}
 & \cellcolor{lightblue}\underline{35.11}
 & \cellcolor{lightblue}\underline{1.30}
 & \cellcolor{lightblue}5.43 \\
\bottomrule
\end{tabular}%
}
\end{table}

\begin{figure*}[t]
  \centering
  \includegraphics[width=0.85\textwidth]{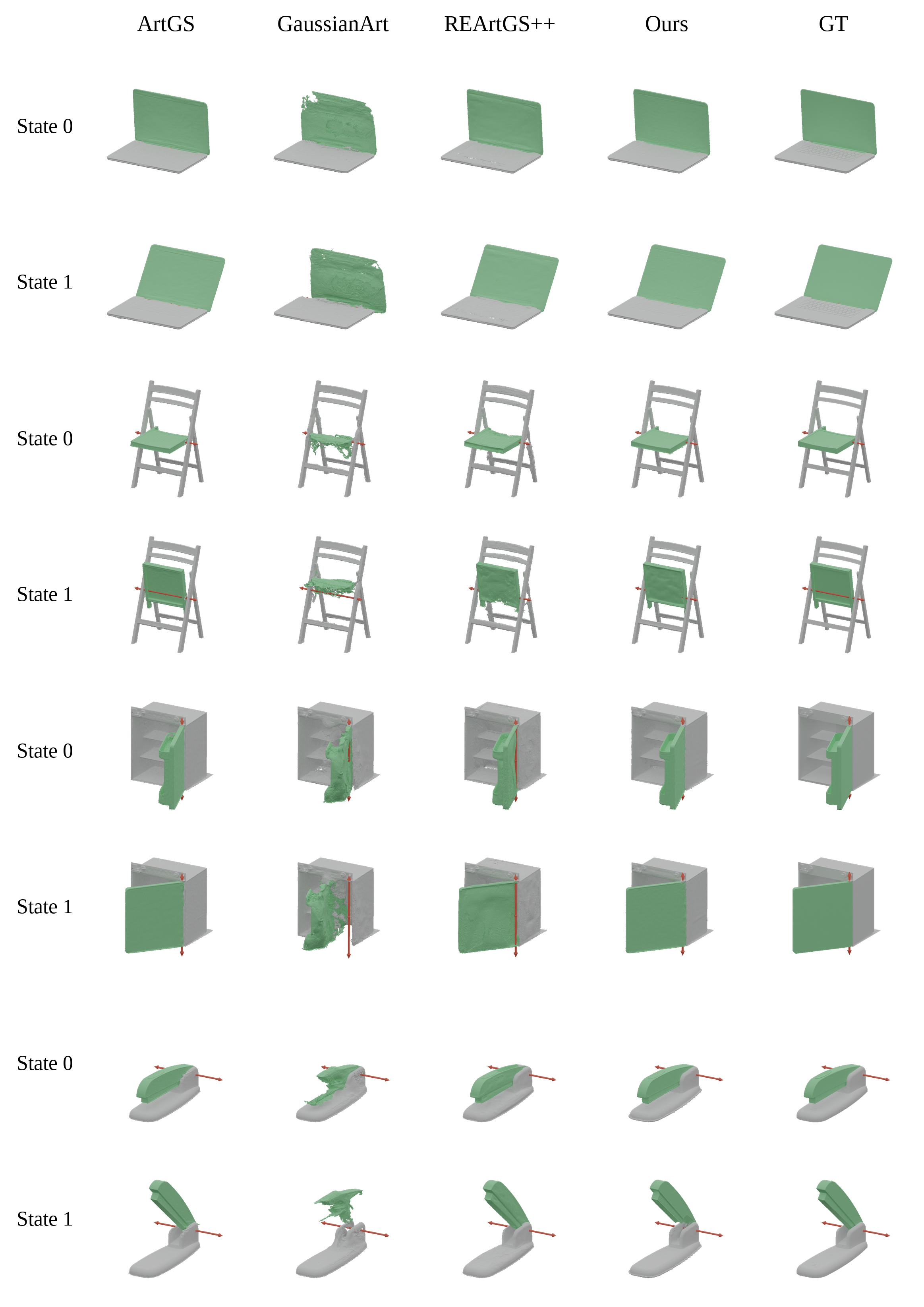}
  \caption{Additional qualitative comparisons on PARIS. StructArt reconstructs clean movable-part geometry with joint axes aligned to GT in both states, whereas GaussianArt and REArtGS++ produce noisy or distorted movable parts, \eg, the laptop screen, the folding-chair seat, and the stapler arm.}
  \label{fig:visual_paris}
\end{figure*}

As shown in Table~\ref{tab:supp_multi_geometry}, StructArt achieves competitive geometric reconstruction performance compared with ArtGS, GaussianArt, and REArtGS++ across DTA-Multi, ArtGS-Multi, and PARIS. In particular, StructArt achieves low movable-part reconstruction errors on the multi-part datasets while maintaining competitive results on both synthetic and real PARIS objects. The qualitative comparisons in Fig.~\ref{fig:visual_paris} further show that StructArt recovers coherent part geometry and accurate joint axes across diverse articulated objects.

\subsection{Qualitative Results}
\label{sec:supp_qualitative}

\begin{figure*}[t]
  \centering
  \includegraphics[width=0.85\textwidth]{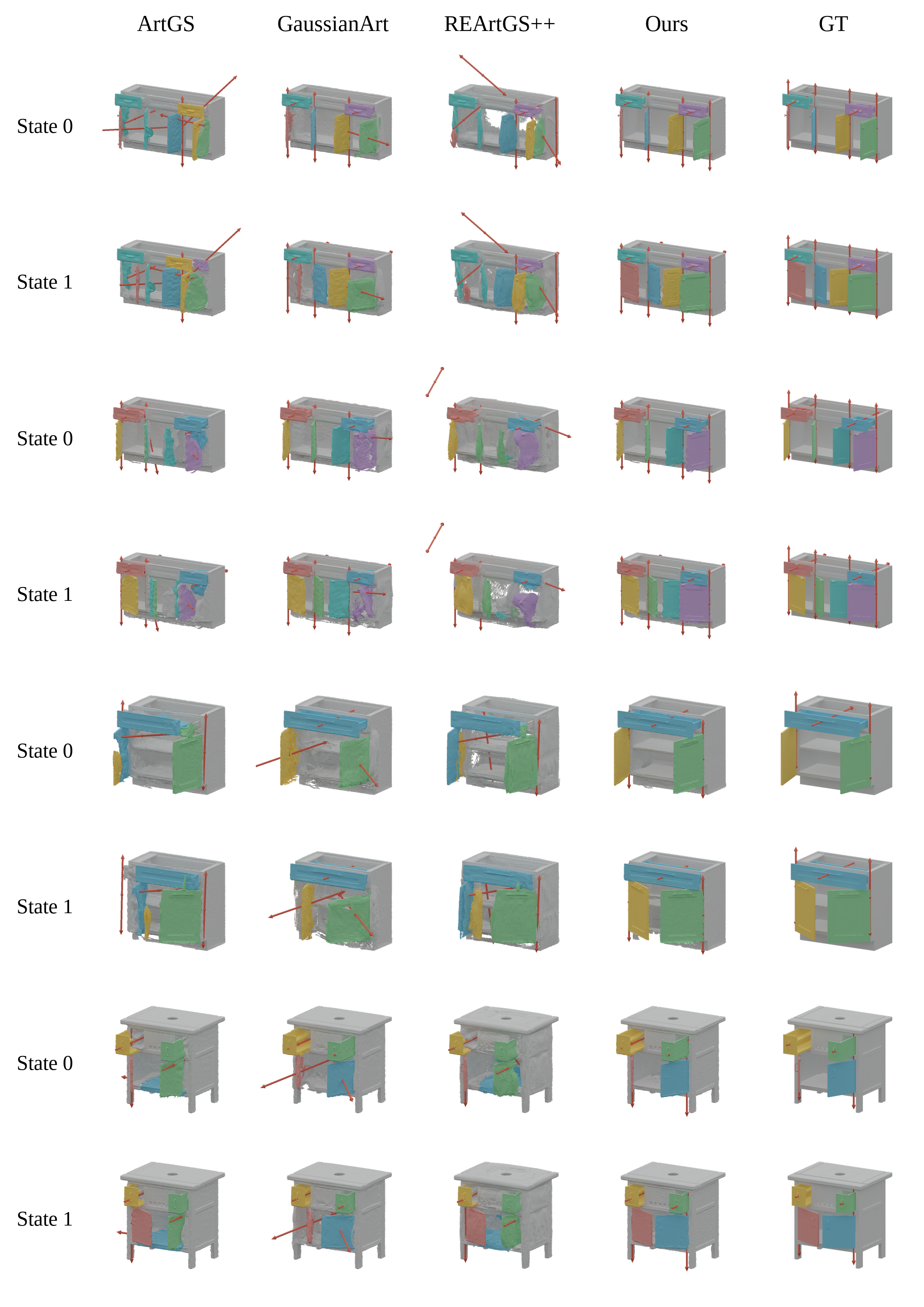}
  \caption{Additional qualitative comparisons on Articulate-100. These multi-part cabinets combine revolute doors and prismatic drawers. The baselines frequently merge or fragment neighboring parts and predict axes that drift away from the hinges or point in wrong directions, whereas StructArt recovers part decompositions and joint axes consistent with GT.}
  \label{fig:artmesh_1}
\end{figure*}

\begin{figure*}[t]
  \centering
  \includegraphics[width=0.85\textwidth]{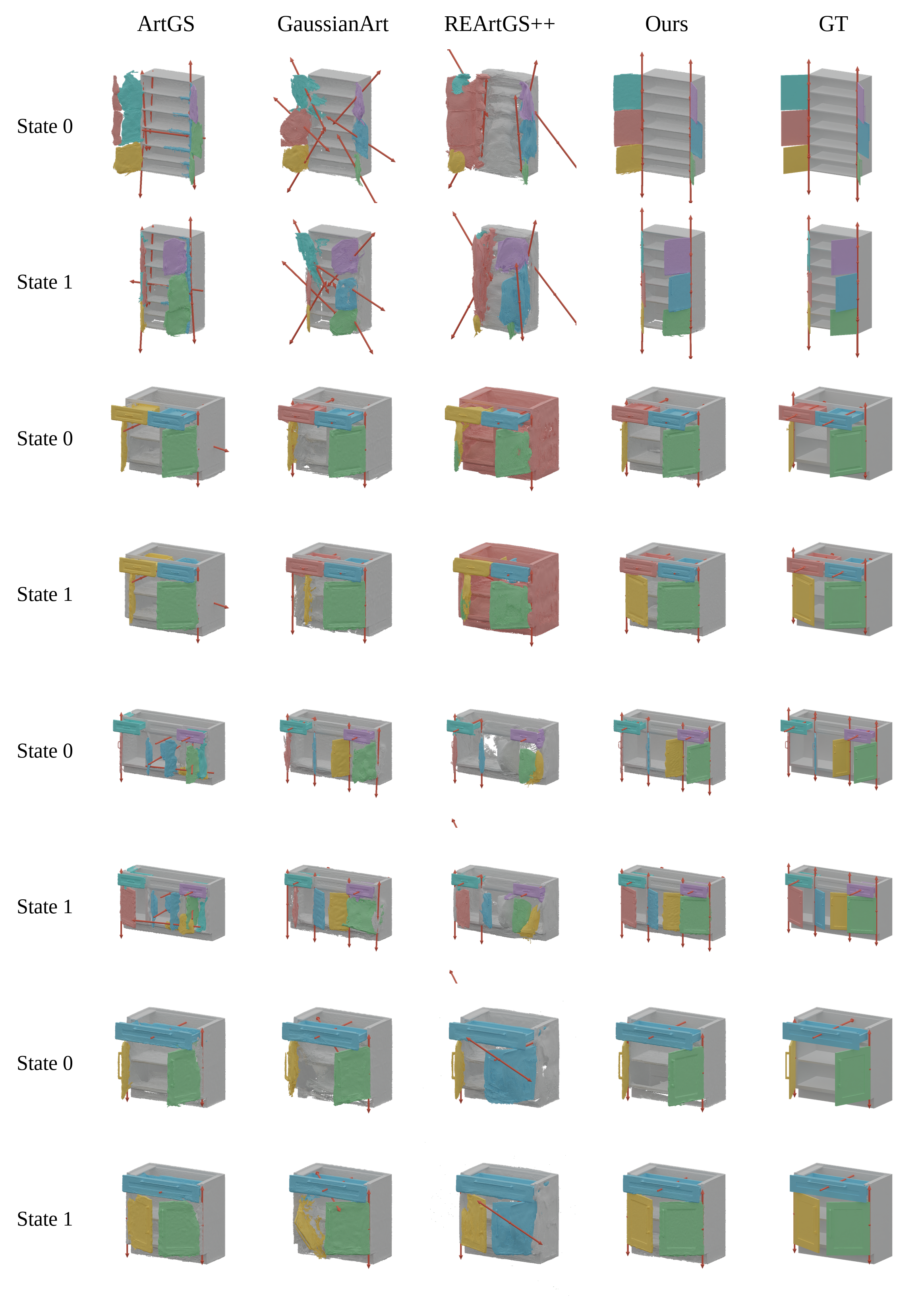}
  \caption{Additional qualitative comparisons on Articulate-100. On densely articulated cabinets, the baselines produce scattered spurious axes and assign large portions of the static body to movable parts (\eg, REArtGS++ in the second example), whereas StructArt keeps each door and drawer as a coherent rigid part with an accurate axis.}
  \label{fig:artmesh_2}
\end{figure*}

\begin{figure*}[t]
  \centering
  \includegraphics[width=0.85\textwidth]{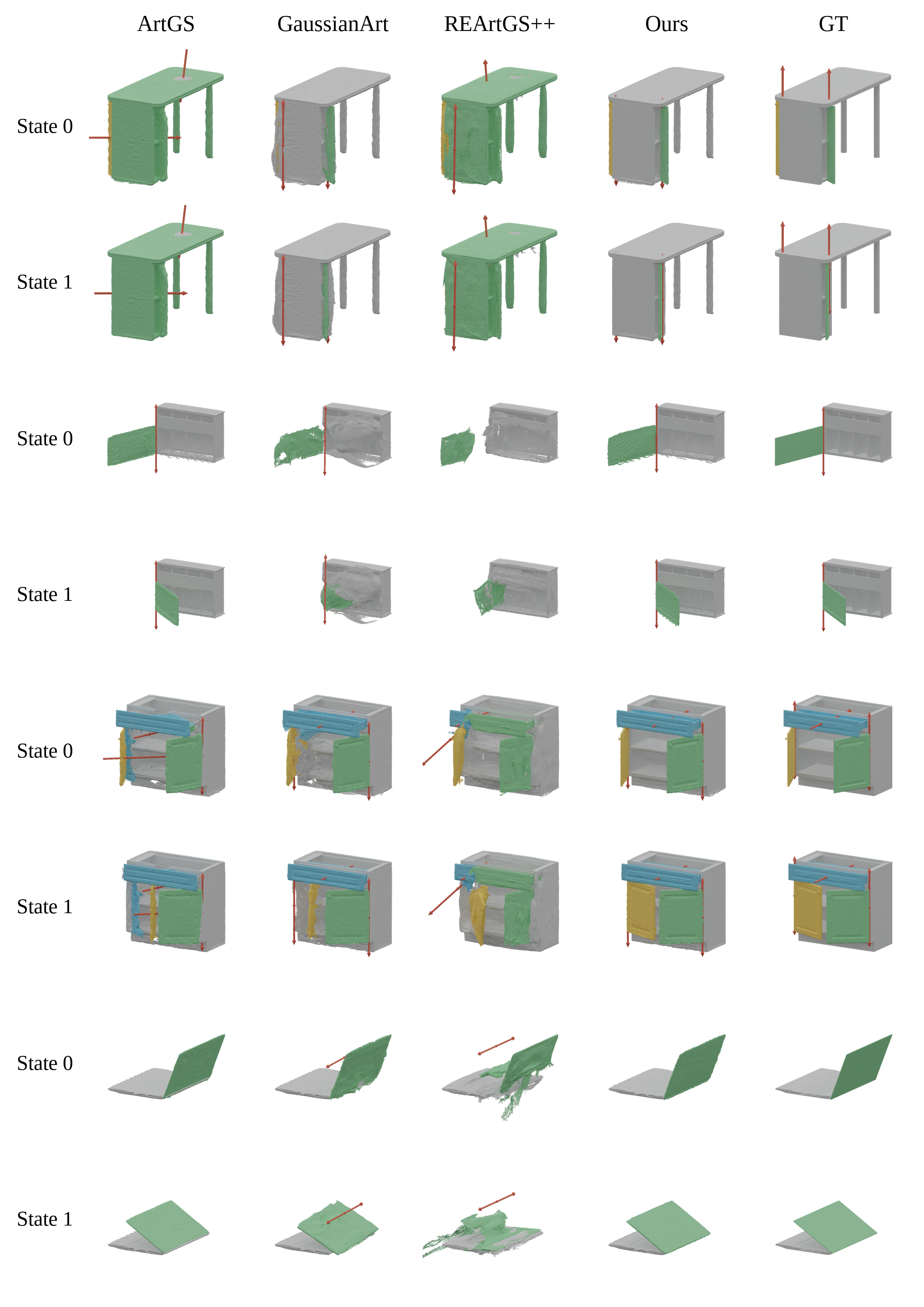}
  \caption{Additional qualitative comparisons on Articulate-100. Even for objects with few movable parts, ArtGS and REArtGS++ assign the static tabletop to the movable door (first example), and REArtGS++ fails to reconstruct the laptop screen (last example); StructArt recovers both the part decomposition and the joint axes.}
  \label{fig:artmesh_3}
\end{figure*}

We provide additional qualitative comparisons on Articulate-100 in Figs.~\ref{fig:artmesh_1}-\ref{fig:artmesh_3}.

\subsection{Simulation}
\label{sec:supp_simulation}

\begin{figure}[t]
  \centering
  \includegraphics[width=\linewidth]{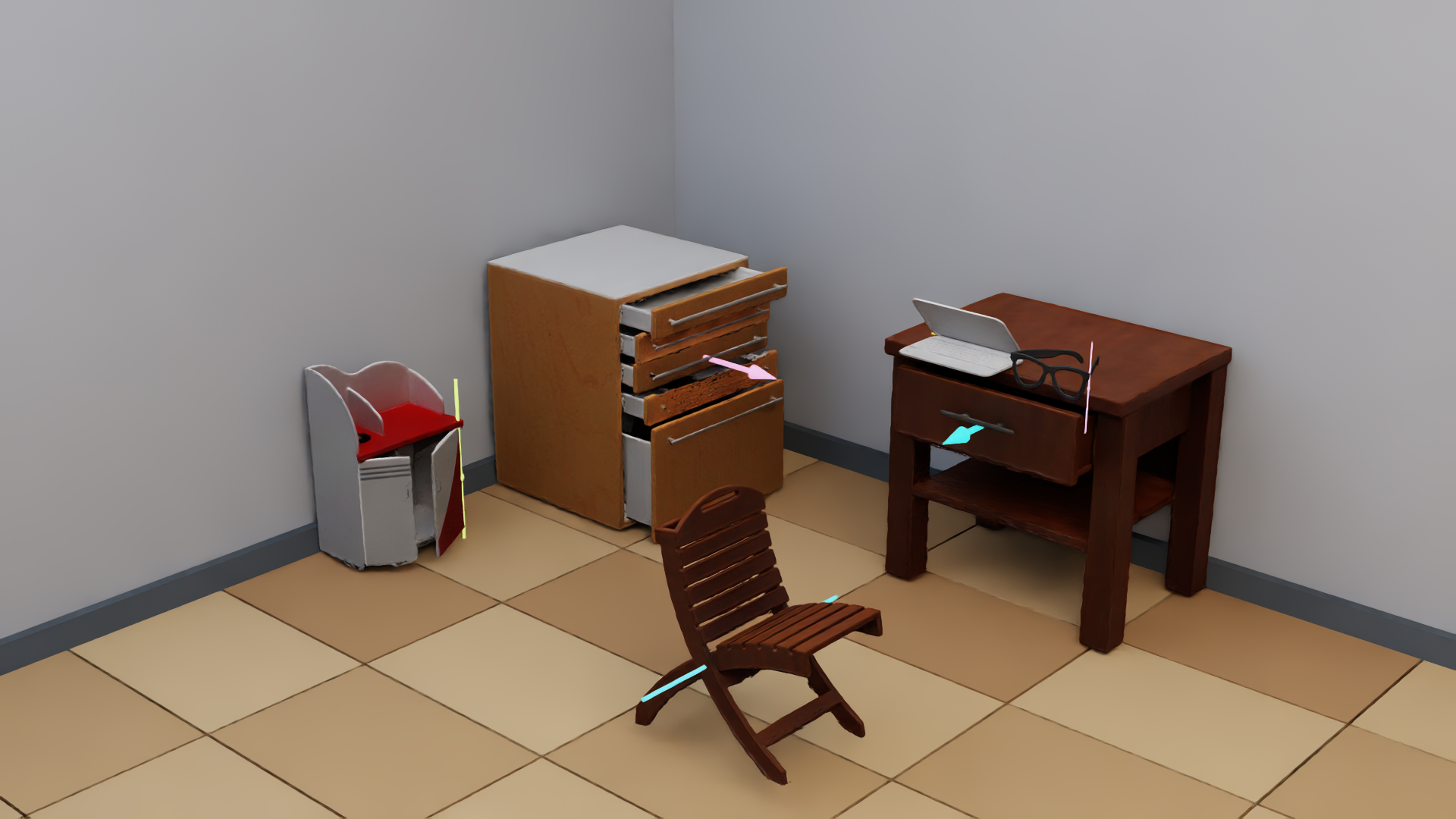}\\[2mm]
  \includegraphics[width=\linewidth]{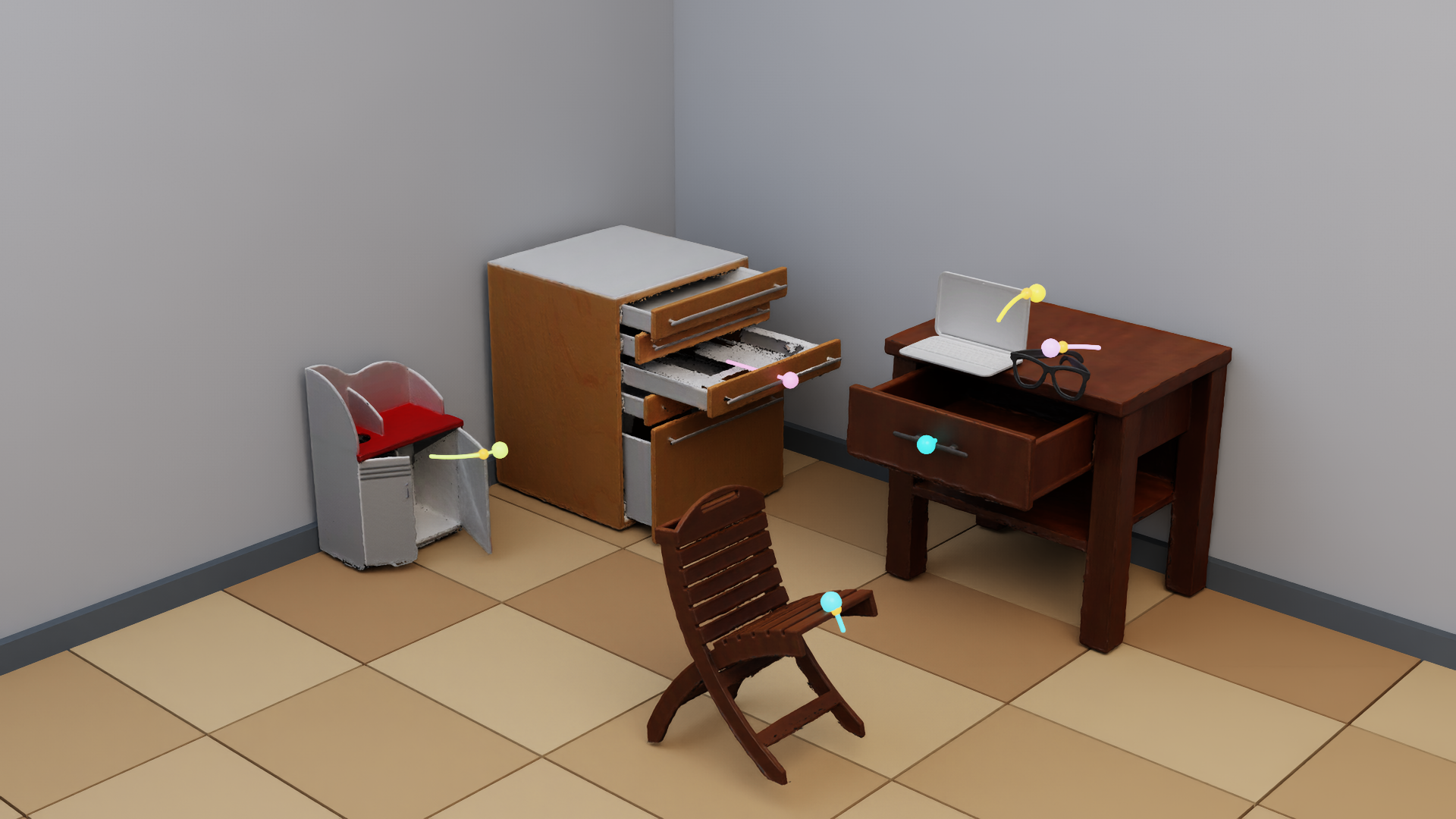}
  \caption{\textbf{Physics simulation in NVIDIA Isaac Sim.}
  Top: articulated assets converted from our part-aware Gaussian geometry and explicit joint parameters. Bottom: the resulting configurations after external forces are applied to the movable links. Revolute parts rotate about the recovered axes, whereas prismatic parts translate along the recovered directions.}
  \label{fig:isaac_sim_showcase}
\end{figure}

We use NVIDIA Isaac Sim to demonstrate that the reconstruction produced by StructArt can be converted into an executable articulated asset. We first separate the part-aware Gaussians according to their part assignments and extract a triangular mesh for each rigid part. These meshes define the visual and collision geometry of the corresponding URDF links, with the static part serving as the root link. The recovered joint parameters provide the URDF kinematic specification: for a revolute joint, the predicted axis point and direction define the joint origin and rotation axis; for a prismatic joint, the predicted translation direction defines the sliding axis. The recovered rotation angle or translation magnitude determines the observed articulation range. The resulting URDF is imported into Isaac Sim for simulation.

We then apply external forces to the movable links and let the physics engine evolve the objects under the recovered joint constraints. As shown in Fig.~\ref{fig:isaac_sim_showcase}, drawers translate along the predicted prismatic directions, while doors, spectacle frames, laptop screens, and folding-chair components rotate about the predicted axes. These results further demonstrate the applicability of StructArt reconstructions to physical simulation, enabling the recovered geometry and kinematics to serve as directly deployable articulated assets for downstream tasks such as robotic simulation, embodied interaction, and VR/AR applications.

\section{Failure Case Analysis and Limitations}
\label{sec:supp_failure}

\begin{figure}[t]
  \centering
  \includegraphics[width=0.48\linewidth]{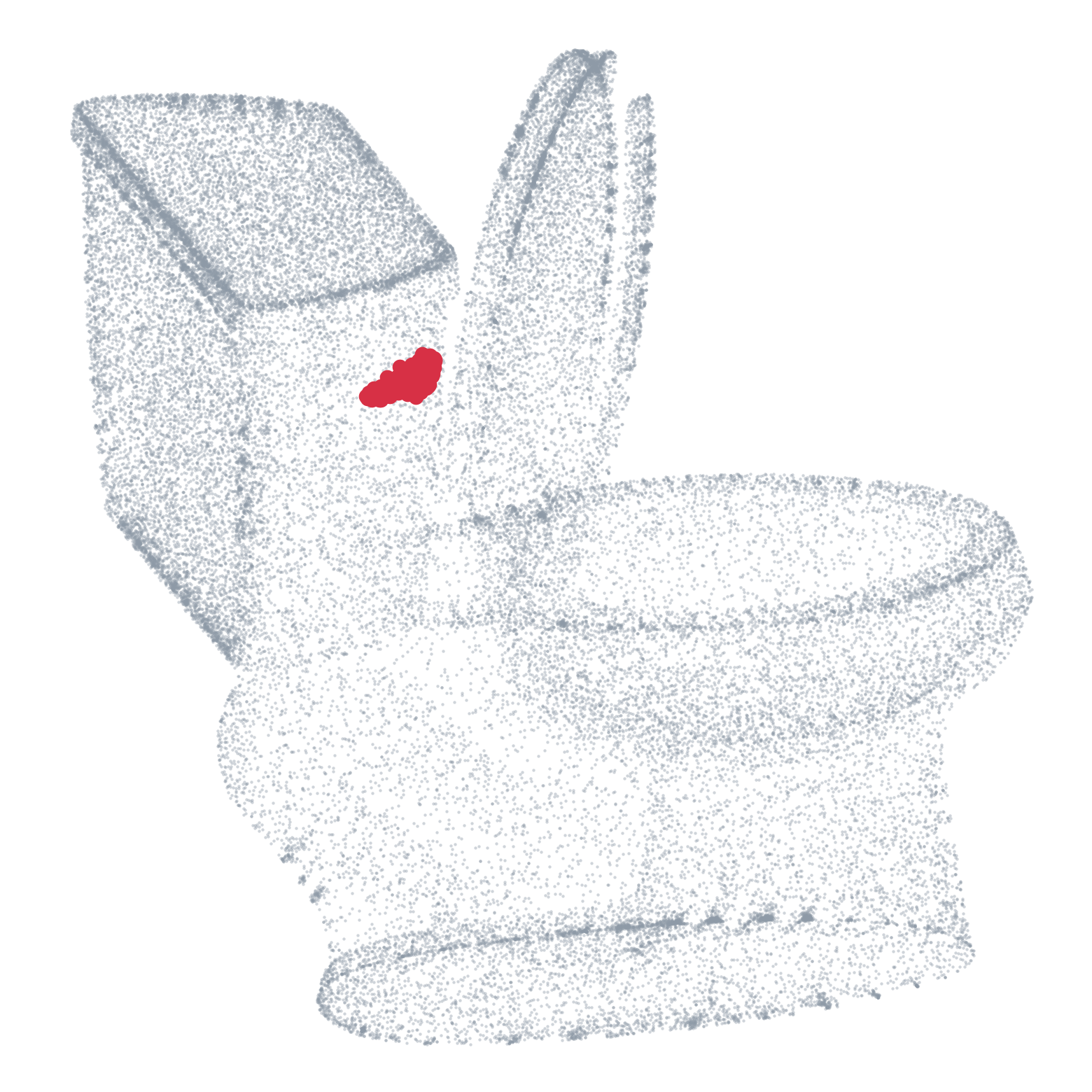}\hfill
  \includegraphics[width=0.48\linewidth]{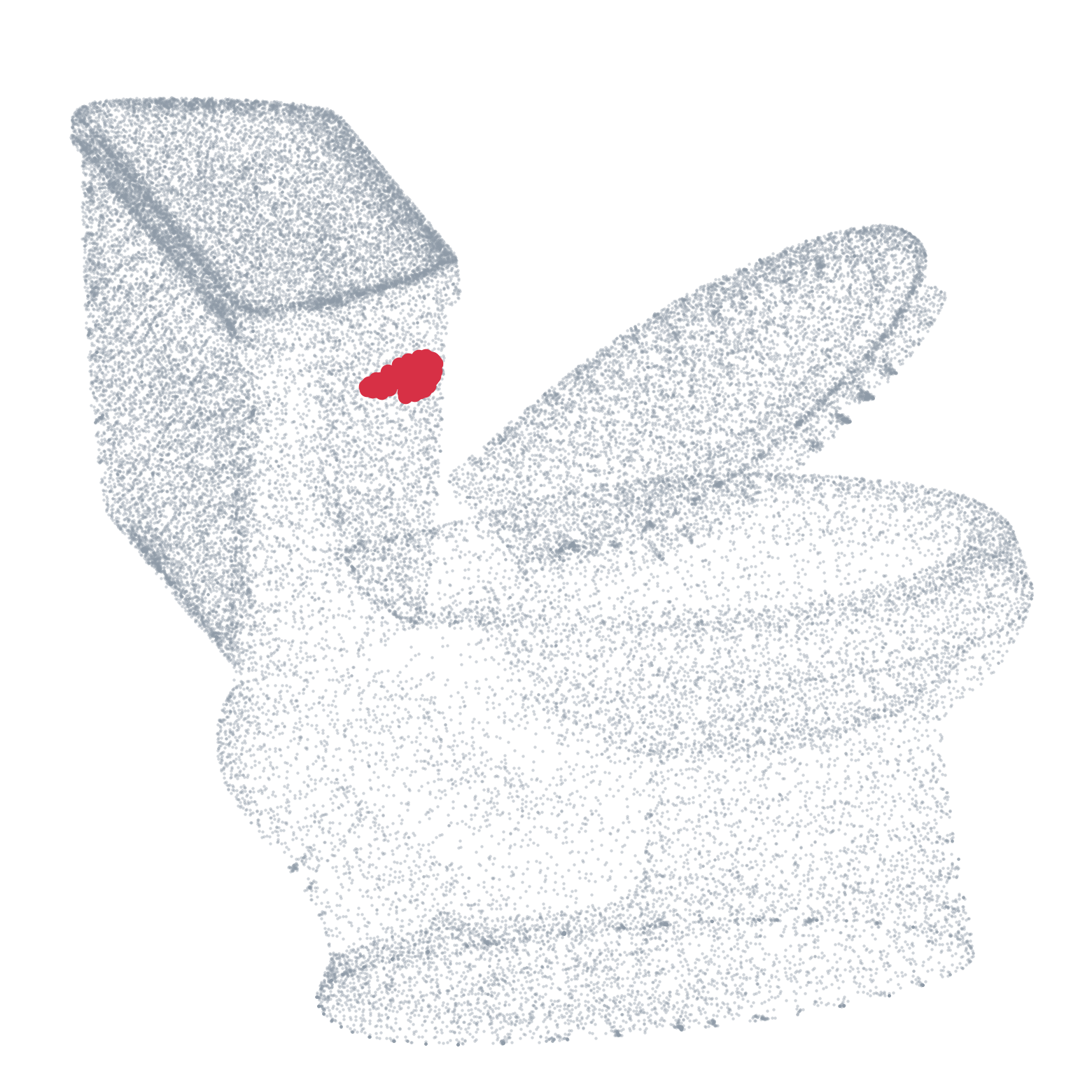}
  \caption{\textbf{Failure caused by a small movable part.}
  The two reconstructed states of \texttt{Toilet\_102621} are shown with the movable lever highlighted in red. Because the lever is supported by only approximately 117--169 Gaussians, the rigid and translation-only hypotheses produce insufficiently discriminative geometric reconstruction errors, causing the revolute lever to be classified as prismatic.}
  \label{fig:failure_toilet_lever}
\end{figure}

\paragraph{Failure case analysis.}
The two revolute–prismatic misclassifications on Articulate-100 occur on two different toilet instances. Figure~\ref{fig:failure_toilet_lever} shows one of them, \textit{Toilet\_102621}, whose ground-truth revolute lever is predicted as prismatic. The main cause is the extremely small movable part: the lever is represented by only approximately 117--169 Gaussians across the two observed states. With such sparse geometric support, the geometries recovered under the rigid and translation-only motion hypotheses yield similar Chamfer distances, so the hypothesis comparison provides insufficient evidence to distinguish rotation from translation. Consequently, the rigid hypothesis does not obtain a clear advantage and the joint-type classifier selects the prismatic model. 

\paragraph{Limitations.}
Our dense-to-structural articulation representation abstracts detailed part-aware Gaussian geometry into compact cross-state structural cues, enabling accurate articulation inference from coherent part-level structure. However, for small parts with sparse Gaussian support, or when occlusion and insufficient view coverage produce substantially different part-aware reconstructions across states, the extracted structural representation can become biased, leading to inaccurate joint-type predictions. A promising future direction is to incorporate generative completion priors to recover unobserved part geometry and provide more stable structural evidence for articulation inference.

\end{document}